\documentclass[10pt,twocolumn,letterpaper]{article}

\usepackage{cvpr}              

\usepackage{graphicx}
\usepackage{amsmath}
\usepackage{amssymb}
\usepackage{booktabs}
\usepackage{multirow}
\usepackage{colortbl}
\usepackage{xspace}
\usepackage{tikz}
\usetikzlibrary{positioning,arrows.meta,shapes.geometric,fit,calc}
\newcommand{\method}{PhysGate\xspace} 

\renewcommand{\paragraph}[1]{\vspace{.35em}\noindent\textbf{#1}\ }

\renewcommand{\method}{\textup{\textsc{LITE}}\xspace} 

\definecolor{cvprblue}{rgb}{0.21,0.49,0.74}
\usepackage{capt-of}
\usepackage[pagebackref,breaklinks,colorlinks,allcolors=cvprblue]{hyperref}

\def\confName{CVPR}
\def\confYear{2027}

\title{Learning to Intervene: Execution-Grounded Policies for Counterfactual Traffic Video Editing}

\author{
Yu Jiang\quad
Xiangyu Li\quad
Yunpeng Bai\quad
Zhaomiao Guo\quad
Qixing Huang
\\
The University of Texas at Austin
}

\begin{document}
\twocolumn[{%
\renewcommand\twocolumn[1][]{#1}%
\maketitle
\vspace{-1.4em}
\begin{center}
\includegraphics[width=\textwidth]{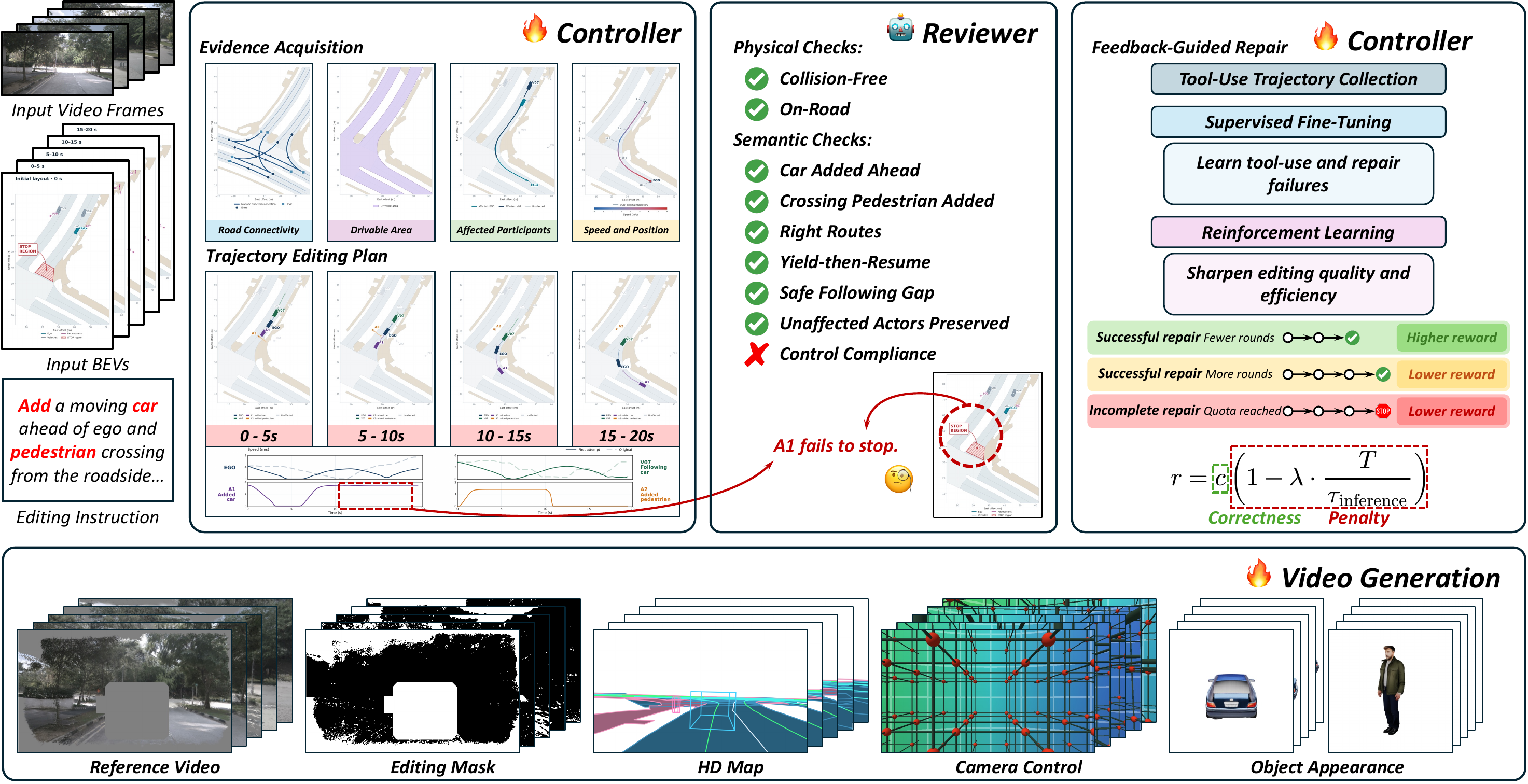}
\captionof{figure}{\textbf{Learning which traffic should respond to an edit.} The edit adds a moving car (A1) ahead of ego and a crossing pedestrian (A2). Ego should yield, then resume, while unaffected traffic follows its recorded trajectories. Our policy proposes interventions; a trajectory solver simulates their effects. Here, the plan avoids collisions, but the added car (A1) fails to stop. Verified demonstrations and assessment rewards teach the policy to repair plans. Only trajectories passing physical and behavioral checks guide video generation.}
\label{fig:teaser}
\end{center}
\vspace{-0.5em}
}]
\begin{abstract}

Counterfactual traffic video editing requires more than changing appearances: adding a crossing pedestrian in front of the ego should make it yield and following vehicles brake, while unaffected traffic keeps its recorded motion. 
Existing editors replay unedited traffic or rely on prompted language agents and motion models trained on logs with limited coverage of such interactions.
We introduce \textbf{\method}, which separates deciding how traffic should respond from rendering that response.
A vision-language policy queries scene evidence, proposes structured interventions, and repairs them using execution feedback. An explicit trajectory solver propagates induced constraints to affected participants while preserving other recorded trajectories. 
We train the policy by imitating verified teacher decisions and then applying multi-turn reinforcement learning with rewards measured on executed trajectories, without video synthesis in the training loop. 
Accepted plans condition a geometry-grounded video diffusion model with instance-indexed multiview appearance references. 
In our trajectory editing evaluation, the learned policy achieves \textbf{1.16$\times$} the instruction-alignment score and \textbf{1.27$\times$} the human-evaluated success rate of its pretrained base, while using \textbf{0.83$\times$} as many interaction rounds on average.
Our system achieves \textbf{2.77$\times$} the end-to-end editing success rate of the strongest evaluated open-source video editing model.
These results demonstrate the value of execution-grounded intervention learning for coherent traffic-video editing.

\end{abstract}
    
\section{Introduction}
\label{sec:intro}

Recorded driving videos show how traffic \emph{did} unfold, not how it \emph{would} unfold if a participant behaved differently. Yet such counterfactuals are valuable for depicting rare and safety-critical situations~\cite{yang2023unisim,wei2024editable,he2026langdrivectrl}. Consider adding a pedestrian into a crosswalk (\cref{fig:teaser}): the ego vehicle should brake and resume after the crossing, its followers may need to slow down, and participants unaffected by the intervention should retain their recorded motion. Removing the pedestrian poses the opposite problem: a stop caused by the pedestrian may be released, but a stop required by a red light must remain. \emph{The challenge is to edit an observed multi-agent interaction, not merely to insert an object into a video.}

Recent driving-video editors and neural simulators can insert, remove, or reroute objects with increasingly realistic rendering~\cite{liang2025driveeditor,Wu_2026_CVPR,jiang2026driveweaver,wang2026horizonforge,yan2025streetcrafter}. However, most require object and camera trajectories to be prescribed; unedited participants may simply replay the source log, even when a new obstacle should make them react. Learned traffic generators provide interactive motion~\cite{zhong2023language,chang2025langtraj,wu2024smart,tan2024prosim}, but resampling motion can also disturb participants unrelated to the requested change. Language-agent editors~\cite{wei2024editable,he2026langdrivectrl} connect grounding, planning, and rendering tools, sometimes with feedback-based revision, but their control strategies are largely defined by prompts or fixed workflows. In all three cases, deciding \emph{who must respond, when, and how to recover from a failed edit} remains difficult.

We address these decisions with \method, which couples a learnable controller with an explicit trajectory solver in an \emph{executable scene} built from calibrated video, tracked actors, and a map. The controller gathers evidence and selects intervention targets, time windows, routes, and behavioral constraints. The solver executes these decisions and propagates necessary traffic responses while keeping unaffected trajectories fixed. 
Each candidate is evaluated \emph{before} image synthesis: collision, road-support, and motion checks, and an evidence-grounded review of instruction alignment.
The resulting feedback identifies violated constraints and relevant motion, allowing the controller to revise its interventions and request more precise measurements. These scene-level outcomes enable reward-based policy learning.

Policy training begins with supervised imitation of verified decisions from successful rollouts of a proprietary vision-language teacher, while rejected actions remain in the context for learning repairs.
Multi-turn reinforcement learning then optimizes trajectory correctness and interaction efficiency using execution-based rewards and a round penalty.
Accepted plans guide rendering from a metric Gaussian reconstruction to provide synchronized geometric conditions for VACE-based video synthesis~\cite{jiang2025vace}.

We evaluate behavior editing, trajectory-conditioned video synthesis, and complete counterfactual edits on nuScenes~\cite{caesar2020nuscenes}. 
On 120 held-out intervention tasks, the learned 27B controller achieves \textbf{1.16$\times$} the instruction-alignment score and \textbf{1.27$\times$} the human-evaluated success rate of its pretrained base, while using \textbf{0.83$\times$} as many interaction rounds on average.
In the end-to-end evaluation, our system achieves \textbf{2.77$\times$} the success rate of the strongest evaluated baseline.
Our contributions are:
\begin{itemize}
    \item \textbf{An execution-grounded editing loop:} a tool-guided framework integrating evidence acquisition, trajectory execution, and feedback-guided repair to coordinate traffic responses.
    \item \textbf{A validated policy training recipe:} supervised imitation of verified teacher decisions followed by multi-turn reinforcement learning improves instruction alignment and interaction efficiency, without video synthesis during policy training.
    \item \textbf{Consistent and controllable video synthesis:} a VACE-based generator that combines synchronized geometric conditions, multiview appearance references, and a rendered camera lattice to improve object consistency and adherence to prescribed camera trajectories.
\end{itemize}

\section{Related Work}
\label{sec:related}

\paragraph{Driving scene editing and controllable video generation.}
Video diffusion models enable the insertion, removal, replacement, and repositioning of traffic participants in recorded driving scenes~\cite{liang2025driveeditor,Wu_2026_CVPR,jiang2026driveweaver,wang2025mirage,zhu2025scenecrafter,fu2025pedestrianediting}.
Geometry-conditioned generators further support novel camera trajectories~\cite{yan2025streetcrafter,zhao2025drivedreamer4d} and user-specified vehicle motion~\cite{wang2026horizonforge}, often using Gaussian scene reconstructions~\cite{chen2025omnire,chen2026dggt}.
These methods determine how an edit \emph{looks} but take its behavior as given: trajectories come from the user or a separate generator, and participants that are not explicitly edited keep their logged motion. 
Our renderer follows this line, conditioning VACE~\cite{jiang2025vace} on Gaussian-rendered geometry and adding instance-indexed appearance attention for identity preservation; our main departure is upstream, in deciding which trajectories should be rendered.

\paragraph{Traffic behavior simulation.}
Rule-based traffic models provide reactive motion control~\cite{treiber2000congested,gulino2023waymax}, while learned models generate interactive trajectories conditioned on language or multimodal prompts~\cite{zhong2023language,tan2024prosim}. 
For scene editing, SIMSplat~\cite{park2026simsplat} propagates interventions to surrounding traffic through learned multi-agent motion prediction. 
Our framework focuses on instruction-driven editing of an observed scene, combining a trajectory solver with a learned controller that determines which participants should respond, when, and how. The solver executes these interventions while preserving the recorded trajectories of unaffected participants.

\paragraph{Language agents and learned tool-use policies.}
Tool-using language agents interleave reasoning, actions, and environment feedback~\cite{yao2023react,shinn2023reflexion}.
In driving, LLM agents coordinate scene editing~\cite{wei2024editable,he2026langdrivectrl} and multiview video generation~\cite{meng2026omnidrive}. 
LangDriveCTRL~\cite{he2026langdrivectrl} uses reviewer feedback to adjust guidance and resample a language-conditioned trajectory diffusion model~\cite{chang2025langtraj} within a fixed loop.
These systems largely rely on prompt- and workflow-defined decision logic.
Learned policies can instead be fine-tuned on interaction trajectories~\cite{zeng2024agenttuning,xi2025agentgym}, although pure imitation can compound errors outside demonstrated states~\cite{ross2011reduction}.
Recent work adds on-policy, multi-turn RL with outcome rewards across search, coding, web, and tool-use environments~\cite{jin2025searchr1,feng2026retool,wei2025webagentr1,qian2025toolrl,wang2025ragen,luo2025agentlightning,shen2025thinkingdoing,vattikonda2025webagent}, including vision-language settings~\cite{wang2025vagen,lu2026vista}.
Concurrently, VideoGen-Agent~\cite{li2026videogenagent} combines teacher imitation with subsequent RL using generated-video quality rewards.
We follow the same imitation-then-RL recipe with GRPO~\cite{shao2024deepseekmath}, but evaluate interactions among traffic participants on executed trajectories, keeping video synthesis outside the policy training loop.

\section{Overview}

We propose \textbf{\method}, a framework for agentic editing of dynamic traffic scenes. An overview is shown in \cref{fig:teaser}.
Interventions such as adding or removing traffic participants or changing the route of the recording vehicle can induce changes in traffic behavior and interactions.
Given a calibrated video $V=\{I_t\}_{t=1}^T$, object tracks, a map, and a user-specified editing instruction $u$, our goal is to generate an edited video $\widetilde V$ that follows the requested change while maintaining coherent scene geometry, plausible traffic interactions, and consistent object identities.

We represent the observed scene as $S=(\mathcal{M},\{C_t\}_{t=1}^{T}, \{\tau_i,B_i,a_i\}_{i=1}^{N} )$,
where $\mathcal{M}$ denotes the map, $C_t$ is the calibrated camera pose, and each tracked instance $i$ is associated with a trajectory $\tau_i$, a sequence of three-dimensional bounding boxes $B_i$, and appearance evidence $a_i$. Our framework consists of three stages: tool-guided behavioral editing, geometry-based condition construction, and conditional video generation.

A learned, tool-guided controller translates editing instructions into coordinated changes to traffic participants and camera motion, iteratively refining its plans using trajectory execution outcomes and assessment feedback. The resulting scene state $\widetilde{S}$ drives an editable Gaussian representation to render geometrically grounded visual conditions. A conditional video diffusion model then synthesizes the edited video, guided by instance-specific multiview appearance references to preserve object identity.
\section{Agentic Behavioral Editing}

\subsection{Tool-guided editing loop}

Given a source scene $S$ and an editing instruction $u$, we formulate behavioral editing as sequential interaction between a controller $\pi_\theta$ and an environment providing tools for scene analysis, trajectory generation, and validation. At iteration $k$, the controller selects an action based on its history:
\begin{equation}
\begin{gathered}
h_k=(o_0,\alpha_0,o_1,\ldots,\alpha_{k-1},o_k),
\\
\alpha_k\sim\pi_\theta(\cdot\mid u,h_k),
\end{gathered}
\end{equation}
where $o_0$ describes the initial environment and $\alpha_k$ specifies an action type and structured arguments. Executing $\alpha_k$ updates the environment state and yields an observation:
\begin{equation}
(x_{k+1},o_{k+1})=\mathcal H(S,u,x_k,\alpha_k).
\end{equation}
The internal state $x_k$ stores the current editing plan, executed trajectories, evidence, and validation records. The observation $o_{k+1}$ exposes relevant information to the controller, such as queried scene evidence, execution diagnostics, review feedback, or visual observations. We organize controller actions into four categories.

\textbf{Evidence acquisition}
To accommodate the controller's limited context window, the initial observation $o_0$ provides compact visual summaries, such as bird's-eye-view (BEV) visualizations of the map and participant trajectories. These summaries convey scene layout and traffic motion while avoiding lengthy numerical descriptions. When trajectory planning or collision checking requires precise numerical information, the controller queries the environment for relevant quantities, such as positions and velocities, from either the source scene or an executed candidate. Detailed scene data are thus accessed on demand, with the numerical content of every observation $o_k$ limited to a compact subset relevant to the current decision.

\textbf{Intervention}
The controller produces a structured plan specifying target instances, intervention intervals, behavioral controls, route changes, and object additions or removals. Unlike prior approaches that rely on generative models~\cite{he2026langdrivectrl,chang2025langtraj,park2026simsplat,wu2024smart}, we use an explicit trajectory solver to translate the plan into concrete trajectories and compute the induced responses of affected traffic participants. Initial proposals and repairs share the same interface.

In our setting, generative motion models~\cite{zhong2023language} struggle to preserve the original trajectories of all vehicles, even when no intervention is requested. They also complicate failure attribution, making it difficult to distinguish errors in the controller's plan from failures of the motion model. Implementation details of the trajectory solver are provided in the supplementary material.

\textbf{Reviewer}
A proprietary VLM~\cite{OpenAI2026Gpt6Astra} assesses instruction alignment using the executed trajectories and tool feedback, while external programs perform constraint checks. The assessment covers both individual behaviors and interaction sequences, such as stopping for a crossing pedestrian and resuming after the pedestrian clears the vehicle's path. The resulting feedback guides the controller in revising unsuccessful plans.

\textbf{Termination}
The controller submits the latest candidate once it passes the required checks and the evidence-based VLM assessment. Otherwise, it continues querying evidence or repairing the plan, terminating without an accepted edit once the execution budget, measured in interaction rounds or tokens, is exhausted. Accepted trajectories are aligned with the video frames to construct the edited scene state $\widetilde{S}$ for visual conditioning. When ego motion is edited, the camera trajectory used for rendering is updated accordingly.

\subsection{Data Construction}

We first construct a table of editing rules specifying edit types and their applicability criteria. We apply these rules to scenes from nuScenes~\cite{caesar2020nuscenes} to enumerate candidate editing instructions. Each resulting task pairs a source scene $S$ with an editing instruction $u$.

For each task, a proprietary model~\cite{OpenAI2026Gpt6Astra} serves as the teacher controller and interacts with the same tools and trajectory solver as the student to generate and refine intervention plans. Each tool call includes a brief rationale in its structured arguments, recording the teacher's stated reasons alongside its actions. We retain only successful rollouts completed within $\tau_{\text{inference}}$ interaction rounds for SFT.

A successful final outcome does not make every intermediate response a valid supervision target. We therefore select eligible controller responses from each retained rollout. Responses containing rejected or unverified intervention plans are excluded from the targets, while the corresponding actions, execution outcomes, and diagnostic feedback remain in the interaction history as context for subsequent successful repairs.
Let $\mathcal{R}$ denote the set of retained complete editing rollouts, and let $\Omega(R)$ denote the indices of selected controller responses in a rollout $R\in\mathcal{R}$. The training set is
\begin{equation}
\mathcal{D}
=
\bigcup_{R\in\mathcal{R}}
\left\{
(u_R,h_{R,k},\alpha_{R,k})
\;\middle|\;
k\in\Omega(R)
\right\}.
\end{equation}

\subsection{Post Training}

\paragraph{Supervised Fine-Tuning}
We initialize the editing policy $\pi_\theta$ from the pretrained
vision-language model \textit{Qwen3.8-27B}~\cite{qwen38}. We minimize the autoregressive loss over response tokens in $\mathcal{D}$:
\begin{equation}
\mathcal{L}_{\text{SFT}}
=
-\sum_{(u,h_k,\alpha_k)\in\mathcal{D}}
\sum_{\ell=1}^{|\alpha_k|}
\log
\pi_\theta
\left(
\alpha_{k,\ell}
\mid
u,h_k,\alpha_{k,<\ell}
\right).
\end{equation}
Only the controller response contributes to the loss; the instruction,
visual observations, previous decisions, and tool feedback serve as context.
We freeze the vision encoder and visual projection layer and train only LoRA adapters in the language backbone during both SFT and RL~\cite{hu2021lora}.

\paragraph{Reinforcement Learning}
Starting from the SFT checkpoint, we further optimize the policy $\pi_\theta$ using GRPO~\cite{shao2024deepseekmath}, implemented in VeRL~\cite{sheng2025hybridflow}. For each training task $(S,u)$, we sample a group of controller--environment rollouts, maximizing the expected reward:
\begin{equation}
\mathcal{J}_{\mathrm{RL}}(\theta)
=
\underset{
\substack{(S,u)\sim\mathcal{P}_\text{RL},\\R\sim\pi_\theta(\cdot|u,S)}
}
{\mathbb{E}}
\left[
c(S,u,R)
\left(
1-\lambda\cdot\frac{T(R)}{\tau_{\mathrm{inference}}}
\right)
\right],
\end{equation}
where $\mathcal{P}_\text{RL}$ is the training distribution and $R$ is a sampled interaction rollout. $T(R)$ is the number of interaction rounds in rollout $R$.

The score $c(S,u,R)\in[0,1]$ is the fraction of checks passed by the most recently generated trajectories, as reported by the reviewer tool. We set $c(S,u,R)=0$ if the rollout generates no trajectories. This graded score helps distinguish different degrees of progress on challenging tasks, while the round-dependent penalty discourages unnecessary evidence queries and tool calls during inference.

For training efficiency, we truncate each rollout when it reaches either $\tau_{\mathrm{RL}}$ rounds or 128K tokens. We also allow at most two assessment reviews per rollout, as the external API calls required by these reviews dominate rollout latency. Additional training details are provided in the supplementary material.
\section{Scene Reconstruction and Conditioning}

We use metric Gaussian reconstruction as an intermediate representation for rendering synchronized conditions for video generation. The resulting conditions combine edited object trajectories, calibrated camera motion, map and object layout, and instance-specific appearance references, providing spatial, temporal, and identity cues for the video model.

\subsection{Metric Gaussian scene reconstruction}

Prior work has studied efficient and effective reconstruction of driving scenes from video~\cite{chen2025omnire}. We therefore use a feed-forward Gaussian reconstruction model to predict depth, camera poses, Gaussian attributes, and dynamic probability maps from the observed frames~\cite{chen2026dggt}. We align these predictions with the calibrated camera poses $\{C_t\}_{t=1}^T$, and then apply refinement and sparsification while keeping the calibrated camera parameters fixed.

Following prior scene representations~\cite{he2026langdrivectrl, wang2026horizonforge}, we decompose the reconstruction into one static background node and a set of dynamic object nodes. Dynamic nodes are identified from motion evidence and object bounding boxes, and their Gaussian observations are stored in local object coordinates. At time $t$, the rendered scene is
\begin{equation}
\mathcal{G}_t
=
\mathcal{G}_{\mathrm{bg}}
\cup
\bigcup_{i\in\mathcal{I}_t}
\widetilde{T}_i(t)\,
\mathcal{G}^{\mathrm{local}}_i(t),
\end{equation}
where $\mathcal{I}_t$ is the set of objects present at time $t$ and $\widetilde{T}_i(t)$ is the edited pose of instance $i$. Object removal therefore changes the set of rendered dynamic nodes while leaving the underlying background representation unchanged. For partially observed objects, a separate reconstruction branch supplies additional appearance evidence for subsequent video synthesis.

\subsection{Synchronized geometric conditions}

We render the edited Gaussian scene using the edited camera trajectory to obtain a reference video $I^{\mathrm{ref}}$. The same camera poses, intrinsics, and frame timestamps are used to render the object layout, target boxes, and HD map. For ego-route edits, the camera trajectory is obtained from the edited ego pose:
\begin{equation}
\widetilde{C}_t
=
\widetilde{T}_{\mathrm{ego}}(t)\,E_{\mathrm{cam}},
\end{equation}
where $E_{\mathrm{cam}}$ is the calibrated camera-to-ego transformation. We
also render a fixed synthetic three-dimensional scaffold from the relative
camera poses to provide an explicit representation of viewpoint motion~\cite{xu2026wonder}.

We use VACE to separate observed content from regions that must be synthesized~\cite{jiang2025vace}. We construct its generation mask $M$, where $M=1$ denotes a region requiring generation, by combining Gaussian opacity, depth confidence, and edit-specific geometric information. Regions with sufficient Gaussian support and reliable depth are retained as known content, while removed objects, newly exposed regions, and incomplete geometry are marked for regeneration. 

These synchronized conditions are encoded into the native VACE context~\cite{jiang2025vace}:
\begin{equation}
\begin{aligned}
c_{\mathrm{ref}}=
\operatorname{Concat}
\left[
E\!\left((1-M)\odot V^{\mathrm{ref}}\right),
E\!\left(M\odot V^{\mathrm{ref}}\right),
\mathcal{P}(M)
\right],
\end{aligned}
\end{equation}
where $E$ is the frozen video VAE and $\mathcal{P}$ denotes the native mask packing operation. The rendered map and object layout sequence $G$, together with the camera scaffold video $L$, are projected into the VACE context space:
\begin{equation}
c=
c_{\mathrm{ref}}
+P_g\!\left(E(G)\right)
+P_{\mathrm{lat}}\!\left(E(L)\right).
\end{equation}
Thus, the reference video, object motion, road layout, and viewpoint change are supplied as synchronized conditions.

\begin{figure*}[htbp]
    \centering
    \includegraphics[width=\textwidth]{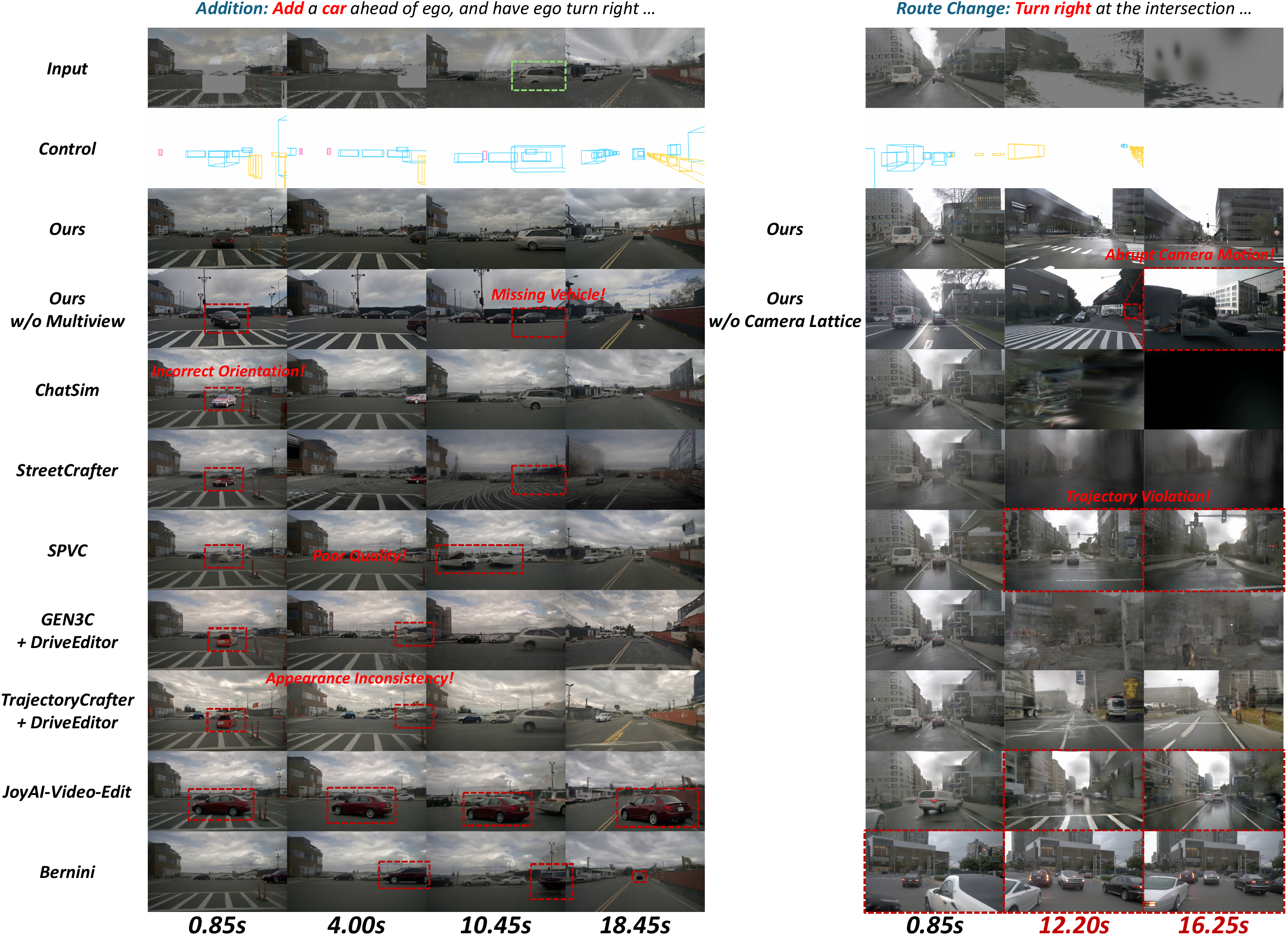}
    \caption{
        \textbf{Qualitative comparison of trajectory-conditioned video synthesis.}
        Left: vehicle addition; right: ego-route change. All methods use the same prescribed object and camera trajectories.
        Unobserved regions in the reference video are shown in gray.
        For clarity, colored map regions are omitted from the HD-map control visualization.
        Our method better preserves object appearance and scene coherence while following the intended camera motion.
        Ablations illustrate the contributions of multiview appearance conditioning and the rendered camera lattice.
        Red boxes highlight representative failure cases. Red timestamps indicate frames after the turn.
    }
    \label{fig:qualitative}
    \vspace{-1em}
\end{figure*}

\subsection{Instance-aware appearance conditioning}

Geometric conditions specify the location and motion of an object but do not fully determine its appearance after large viewpoint or trajectory changes. We therefore construct an instance-indexed appearance bank. For each vehicle or pedestrian, segmented observations are reconstructed into a canonical object asset~\cite{podell2024sdxl,zhou2026gena3d}, and canonical multiviews are rendered around the asset. These views are associated with the corresponding instance identity rather than with a particular video frame~\cite{hu2026wantofight}.

These multiviews are encoded separately and retained as distinct appearance tokens. At each VACE block, video features query the appearance tokens of instances whose projected regions overlap the corresponding video tokens:
\begin{equation}
\begin{gathered}
Q_q^\ell=W_Q^\ell\operatorname{LN}(h_q^\ell),
\\
K_q^\ell=
\operatorname{Concat}_{i\in\mathcal{I}(q)}
W_K^\ell\operatorname{LN}(F_i),
\\
V_q^\ell=
\operatorname{Concat}_{i\in\mathcal{I}(q)}
W_V^\ell\operatorname{LN}(F_i),
\end{gathered}
\end{equation}
where $h_q^\ell$ is the feature of video token $q$ at block $\ell$, $F_i$ contains the multiview appearance tokens of instance $i$, and $\mathcal{I}(q)$ is the set of eligible instances for query $q$. The appearance residual is
\begin{equation}
\begin{gathered}
\Delta h_q^\ell
=
W_O^\ell
\operatorname{Attention}
\left(Q_q^\ell,K_q^\ell,V_q^\ell\right),
\\
\widetilde{h}_q^\ell=h_q^\ell+\Delta h_q^\ell.
\end{gathered}
\end{equation}
The same instance-indexed appearance bank is therefore available whenever an object appears in a new image region, helping preserve its identity as its trajectory or the camera viewpoint changes.

\section{Experiments}

We evaluate our framework at three levels: trajectory intervention, trajectory-conditioned video synthesis, and end-to-end traffic scene editing. 
We fine-tune \textit{Qwen3.8-27B}~\cite{qwen38} as the student controller and \textit{Wan2.1 VACE-14B}~\cite{jiang2025vace} for video generation, using only data derived from nuScenes~\cite{caesar2020nuscenes}.

\paragraph{Baselines}
For trajectory intervention, we compare our fine-tuned controller with the teacher and base student models within our editing loop.
We also include CTG++~\cite{zhong2023language} as a language-guided traffic generation baseline and the motion agent of ChatSim~\cite{wei2024editable} as an agentic editing baseline.
For trajectory-conditioned video synthesis, we compare against ChatSim~\cite{wei2024editable} as a 3D rendering baseline using our prescribed object and camera trajectories;
StreetCrafter~\cite{yan2025streetcrafter} and SPVC~\cite{li2026spvc} as diffusion-based synthesis baselines;
and two composite baselines that combine GEN3C~\cite{ren2025gen3c} or TrajectoryCrafter~\cite{yu2025trajectorycrafter} for camera control and then use DriveEditor~\cite{liang2025driveeditor} for object editing.
For end-to-end traffic scene editing, we compare our full pipeline with ChatSim~\cite{wei2024editable} and general-purpose video editing models, including 
JoyAI-Video-Edit~\cite{xiao2026joyai} and Bernini~\cite{team2026bernini}.

\paragraph{Metrics}
For trajectory intervention, we evaluate realism using collision rate (CR), off-road rate (OR), and car-following time-to-collision (TTC)~\cite{dauner2024navsim}.
Instruction alignment is assessed through the review mechanism in our editing loop, and we additionally report a human-evaluated success rate.
Interaction efficiency is measured by the average number of rounds and tokens consumed per rollout.
For trajectory-conditioned video synthesis,
we evaluate image quality using FID~\cite{heusel2017gans}, CLIP-IQA+~\cite{wang2023exploring,zhou2026drivinggen}, and MUSIQ~\cite{ke2021musiq};
video quality using FVD~\cite{unterthiner2018towards} and $\text{CLIP}^{\text{temp}}$~\cite{li2026spvc,bai2025recammaster};
object consistency using MAD~\cite{zhang2026towards} and NTA-IoU~\cite{zhao2025drivedreamer4d};
background preservation using BAS~\cite{wang2026horizonforge};
and 3D consistency~\cite{duan2025worldscore}.
For end-to-end traffic scene editing, we complement model-based metrics for image quality, video quality, and 3D consistency with human evaluation of instruction alignment.

\subsection{Trajectory Intervention}

\begin{table*}[t]
    \centering
    \caption{
        \textbf{Quantitative comparison of trajectory editing methods.}
        We compare our controllers, fine-tuned from \textit{Qwen3.8-27B} using SFT and SFT+RL, with the base model, teacher model, CTG++~\cite{zhong2023language}, and ChatSim~\cite{wei2024editable}.
        Alignment is averaged across tasks using one rollout (@1) or the best of three rollouts (@3) per task; all other metrics are averaged over rollouts.
        SFT and subsequent RL progressively improve instruction alignment and interaction efficiency, with SFT+RL using half as many tokens as the base model. Token usage is normalized to the base model.
    }
    \vspace{-0.5em}
    \label{tab:trajectory_modification}

    \small
    \setlength{\tabcolsep}{5pt}
    \renewcommand{\arraystretch}{0.95}
    \resizebox{0.85\textwidth}{!}{%
    \begin{tabular*}{\textwidth}
        {@{\extracolsep{\fill}}lcccccccc@{}}
        \toprule
        \multirow{2}{*}{Method}
        & \multirow{2}{*}{Setting}
        & \multirow{2}{*}{Alignment (\%) $\uparrow$}
        & \multirow{2}{*}{Success Rate (\%) $\uparrow$}
        & \multicolumn{3}{c}{Traffic Realism}
        & \multicolumn{2}{c}{Efficiency} \\
        \cmidrule(lr){5-7}
        \cmidrule(lr){8-9}
        & & &
        & CR (\%) $\downarrow$
        & OR (\%) $\downarrow$
        & TTC (s) $\uparrow$
        & Avg. Rounds $\downarrow$
        & Rel. Tokens $\downarrow$ \\
        \midrule

        Teacher~\cite{OpenAI2026Gpt6Astra}
        & -- & 92.56 & 97.50 & 2.50 & 0.00 & 1.84 & 16.92 & -- \\

        \midrule

        \multirow{2}{*}{Qwen Base}
        & @1 & 71.83
        & \multirow{2}{*}{71.67}
        & \multirow{2}{*}{0.00}
        & \multirow{2}{*}{0.00}
        & \multirow{2}{*}{1.91}
        & \multirow{2}{*}{19.06}
        & \multirow{2}{*}{$1.00\times$} \\
        & @3 & 85.62 & & & & & \\
        
        \cmidrule(lr){3-9}
        \multirow{2}{*}{Qwen SFT}
        & @1 & 79.08
        & \multirow{2}{*}{86.67}
        & \multirow{2}{*}{1.67}
        & \multirow{2}{*}{0.00}
        & \multirow{2}{*}{1.78}
        & \multirow{2}{*}{18.07}
        & \multirow{2}{*}{$0.60\times$} \\
        & @3 & 86.51 & & & & & \\
        
        \cmidrule(lr){3-9}
        \multirow{2}{*}{\textbf{Qwen SFT+RL}}
        & @1 & \textbf{83.27}
        & \multirow{2}{*}{\textbf{90.83}}
        & \multirow{2}{*}{0.00}
        & \multirow{2}{*}{0.00}
        & \multirow{2}{*}{1.77}
        & \multirow{2}{*}{\textbf{15.85}}
        & \multirow{2}{*}{$\mathbf{0.50\times}$} \\
        & @3 & \textbf{87.76} & & & & & \\

        \midrule

        CTG++~\cite{zhong2023language}
        & -- & 58.89 & 25.00 & 34.17 & 30.83 & 1.64 & -- & -- \\

        ChatSim~\cite{wei2024editable}
        & -- & 67.47 & 7.50 & 26.67 & 5.00 & 1.33 & -- & -- \\

        \bottomrule
    \end{tabular*}
    }
    \vspace{-0.5em}
\end{table*}

\begin{table*}[htbp]
    \centering
    \definecolor{best}{rgb}{0.97,0.60,0.77}    
    \definecolor{second}{rgb}{0.99,0.84,0.90}  
    \setlength{\fboxsep}{1pt}                  
    \caption{
        \textbf{Quantitative comparison of trajectory-conditioned video synthesis.}
        We compare our method with rendering-based, diffusion-based, and composite baselines. Our method achieves the best or competitive performance across quality and consistency metrics.
        \protect\colorbox{best}{\strut Best} and
        \protect\colorbox{second}{\strut second} values are shaded.
    }
    \vspace{-0.5em}
    \label{tab:trajectory_conditioned_video_synthesis}
    \small
    \setlength{\tabcolsep}{4pt}
    \renewcommand{\arraystretch}{1.1}
    \resizebox{\textwidth}{!}{%
    \begin{tabular}{lcccccccccc}
        \toprule
        \multirow{2}{*}{Method}
        & \multicolumn{3}{c}{Image Quality}
        & \multicolumn{2}{c}{Video Quality}
        & \multicolumn{2}{c}{Object Consistency}
        & \shortstack{Bg. Preservation$^*$}
        & \shortstack{3D Consistency}
        & Efficiency \\
        \cmidrule(lr){2-4}
        \cmidrule(lr){5-6}
        \cmidrule(lr){7-8}
        \cmidrule(lr){9-9}
        \cmidrule(lr){10-10}
        \cmidrule(lr){11-11}
        & FID $\downarrow$
        & CLIP-IQA+ $\uparrow$
        & MUSIQ $\uparrow$
        & FVD $\downarrow$
        & $\mathrm{CLIP}^{\mathrm{temp}} \uparrow$
        & MAD $\downarrow$
        & NTA-IoU $\uparrow$
        & BAS $\uparrow$
        & WorldScore-3D $\uparrow$
        & Time (min) $\downarrow$ \\
        \midrule

        ChatSim~\cite{wei2024editable}
        & 43.73 & 0.4557 & 50.99 & 486.1 & 0.9358 & 0.2698 & \cellcolor{second}0.1547 & \cellcolor{second}0.8520 & 27.33 & \cellcolor{best}1.4 \\

        \midrule

        StreetCrafter~\cite{yan2025streetcrafter}
        & 63.84 & 0.4421 & 49.44 & 811.8 & \cellcolor{second}0.9481 & 0.2672 & 0.0660 & 0.8112 & 17.19 & \cellcolor{second}2.5 \\

        SPVC~\cite{li2026spvc}
        & \cellcolor{best}28.37 & \cellcolor{second}0.4872 & \cellcolor{second}54.32 & 543.4 & \cellcolor{best}0.9527 & 0.2537 & 0.0899 & \cellcolor{best}0.8683 & \cellcolor{second}37.15 & 9.3$^\dagger$ \\

        \midrule

        GEN3C~\cite{ren2025gen3c} $+$ DriveEditor~\cite{liang2025driveeditor}
        & 31.53 & 0.4102 & 42.68 & \cellcolor{second}471.9 & 0.9419 & \cellcolor{second}0.2536 & 0.0661 & 0.8366 & 32.38 & 10.6 \\

        TrajectoryCrafter~\cite{yu2025trajectorycrafter} $+$ DriveEditor~\cite{liang2025driveeditor}
        & 32.69 & 0.4035 & 42.28 & \cellcolor{best}470.5 & 0.9447 & 0.2548 & 0.1060 & 0.8257 & 14.75 & 4.3 \\

        \midrule

        \textbf{Ours}
        & \cellcolor{second}31.50 & \cellcolor{best}0.5455 & \cellcolor{best}57.32 & 480.6 & 0.9427 & \cellcolor{best}0.2408 & \cellcolor{best}0.1735 & 0.8481 & \cellcolor{best}38.02 & 5.4 \\

        \bottomrule
    \end{tabular}%
    }
    \par\vspace{3pt}
    \begin{minipage}{\textwidth}
        \footnotesize
        \raggedright

        $^{*}$~BAS is evaluated only on addition and deletion tasks, as route changes require synthesizing background not observed in the reference video.
        
        $^{\dagger}$~All runtimes are measured in our setup without aggressive inference optimizations. The reported runtime for SPVC corresponds to generating 25 frames.
    \end{minipage}
    \vspace{-2em}
\end{table*}

We evaluate on a held-out set of 120 scene--instruction pairs excluded from both SFT and RL, comprising 40 tasks each for object addition, object removal, and route changes.
As shown in \cref{tab:trajectory_modification}, our framework, equipped with an explicit trajectory solver, achieves substantially better traffic realism than CTG++~\cite{zhong2023language}, which uses LLM-generated loss functions to guide diffusion-based trajectory generation.
Our framework also outperforms ChatSim~\cite{wei2024editable} in trajectory safety and instruction alignment, supporting that our design of combining evidence acquisition, trajectory execution, and feedback-guided repair is effective for generating plausible and instruction-aligned editing plans.

With the tools and trajectory solver held fixed, SFT and subsequent RL sharpen the controller's responses, improving tool-use reliability and the planning of interactions among traffic participants.
Relative to the base model, the final controller achieves \textbf{1.16$\times$} the instruction-alignment score and \textbf{1.27$\times$} the human-evaluated success rate, reduces the proportion of rollouts that produce no trajectories from 2.5\% to \textbf{zero}.
Compared with SFT, RL further reduces average interaction rounds and token consumption to \textbf{0.88$\times$} and \textbf{0.83$\times$}, respectively.
These gains are consistent with the round penalty encouraging more efficient evidence acquisition and tool use.
Visualizations of the results are provided in the supplementary material.

\subsection{Conditioned Video Synthesis}

We fine-tune \textit{Wan2.1 VACE-14B}~\cite{jiang2025vace} on the nuScenes~\cite{caesar2020nuscenes} training split using a video reconstruction objective, with degraded reference videos rendered after applying sparsification and sparse-view filtering to the scene Gaussians.
For evaluation, we construct 124 scene--instruction pairs from the validation split after filtering out static and redundant scenes.
We report image quality, video quality, consistency, and inference efficiency.
All methods generate 49-frame videos, except SPVC, which generates 25 frames.
Inference time is measured on a single RTX PRO 6000 Blackwell GPU.

As shown in \cref{tab:trajectory_conditioned_video_synthesis}, our method achieves leading performance in image quality, object consistency, and 3D consistency, while maintaining comparable video quality.
Compared with GEN3C~\cite{ren2025gen3c}, which guides video generation with renderings of a 3D point-cloud cache, our pipeline uses Gaussian-rendered reference videos and achieves higher 3D consistency with lower inference time.

A qualitative comparison with all baselines is shown in \cref{fig:qualitative}.
The multiview appearance branch supplies identity cues for inserted objects, while HD-map conditions provide spatial context for their placement.
Our method achieves better object consistency than rendering-based ChatSim~\cite{wei2024editable} and the DriveEditor-based composite baselines~\cite{liang2025driveeditor}.
In the illustrated example, ChatSim renders the inserted car with an incorrect orientation, while the DriveEditor baseline exhibits changes in the car's color across frames despite using bounding boxes and a reference image.
These gains may stem from the combination of generative refinement and joint conditioning on object appearance, scene geometry, and camera motion, which helps correct rendering artifacts and reduce inconsistencies introduced by separate camera and object editing stages.

SPVC~\cite{li2026spvc} achieves higher BAS on addition and deletion tasks, potentially benefiting from its additional original-video reference.
This reference supplies background appearance cues but lengthens the token sequence processed by the diffusion model, leading to higher inference latency.
However, its control over object appearance and adherence to the prescribed camera trajectories remain limited, as illustrated in \cref{fig:qualitative}.
Our model also exhibits drift under large camera displacements.
These observations highlight the need to better balance the use of reference-video information, consistency under large viewpoint changes, and inference efficiency.

\subsection{End-to-end Editing Evaluation}

We evaluate the complete pipeline on the same 120 scene--instruction pairs used in the trajectory editing experiment.
As shown in \cref{tab:end_to_end}, and visualized in \cref{fig:qualitative}, our method achieves substantially higher success rates across all editing categories, with the largest advantage on route changes. Our explicit trajectory representation allows the intervention and the responses of affected traffic participants to be planned jointly.
These gains in editing success are accompanied by competitive image quality and the highest temporal and 3D consistency scores among the compared editing methods.
ChatSim's slightly higher CLIP-IQA+ score despite its low success rate further shows that perceptual quality alone cannot establish whether the requested edit has been realized.

The evaluated general-purpose video editing models~\cite{team2026bernini,xiao2026joyai} show some ability to add or remove objects, but struggle with behavioral changes such as rerouting or stopping and waiting.
Such behavioral edits are particularly important for training downstream driving models~\cite{wang2026behaviorworldgen}, as appearance changes and object addition or removal alone cannot cover the diverse traffic behaviors and interactions these models need to learn.
Qualitative comparisons are listed in the supplementary material.

\begin{table}[htbp]
    \centering
    \caption{
        \textbf{End-to-end traffic scene editing performance.}
        We compare our full pipeline with ChatSim~\cite{wei2024editable} and general-purpose video editing models. Our method achieves the highest human-evaluated success rates across all edit types.
    }
    \vspace{-1em}
    \label{tab:end_to_end}
    \small
    \setlength{\tabcolsep}{2.5pt}
    \renewcommand{\arraystretch}{1.1}
    \resizebox{\columnwidth}{!}{%
    \begin{tabular}{@{}lcccccccc@{}}
        \toprule
        \multirow{2}{*}{Method}
        & \multirow{2}{*}{CIQ+ $\uparrow$}
        & \multirow{2}{*}{MIQ $\uparrow$}
        & \multirow{2}{*}{$\mathrm{CLIP}^{\mathrm{t}} \uparrow$}
        & \multirow{2}{*}{WS-3D $\uparrow$}
        & \multicolumn{4}{c}{Success Rate $\uparrow$} \\
        \cmidrule(lr){6-9}
        & & & & 
        & Add.
        & Del.
        & Route
        & Overall \\
        \midrule

        Source
        & 0.5538 & 58.55 & 0.9437 & 50.04 & -- & -- & -- & -- \\
        
        \midrule

        ChatSim~\cite{wei2024editable}
        & \textbf{0.4875} & 52.48 & 0.9413 & 37.10 & 2/40 & 9/40 & 0/40 & 11/120 \\

        JoyAI~\cite{xiao2026joyai}
        & 0.4084 & 52.76 & 0.9341 & 24.06 & 8/40 & 9/40 & 0/40 & 17/120 \\
        
        Bernini~\cite{team2026bernini}
        & 0.4812 & 53.51 & 0.9415 & 33.97 & 12/40 & 13/40 & 1/40 & 26/120 \\

        \midrule

        \textbf{Ours}
        & 0.4853 & \textbf{54.01} & \textbf{0.9458} & \textbf{37.48} & \textbf{28/40} & \textbf{17/40} & \textbf{27/40} & \textbf{72/120} \\

        \bottomrule
    \end{tabular}%
    }
    \vspace{-1em}
\end{table}

\subsection{Ablation and Discussion}

We ablate the multiview appearance branch and the rendered camera lattice, with qualitative comparisons shown in \cref{fig:qualitative}.
The multiview appearance branch helps preserve both the appearance and presence of objects.
In the illustrated example, removing this branch produces an incorrectly oriented vehicle, while another vehicle is missing in a later frame.
The orientation error highlights the role of multiview cues in synthesizing viewpoint-consistent object appearance. The missing vehicle suggests a complementary role of the branch: supplying object-specific visual evidence to compensate for incomplete Gaussian reconstruction and reduce object omissions.

The rendered camera lattice~\cite{xu2026wonder} provides image-space motion cues for the prescribed camera trajectory, supporting trajectory adherence and 3D consistency.
Without this representation, the ablated model exhibits excessive viewpoint changes in the turning example.
When a turn exposes regions with little reference support, background synthesis relies largely on generative priors, and the lattice guides background motion along the prescribed camera trajectory to maintain spatial coherence and temporal continuity.

Waiting for the external reviewer dominates rollout latency during both policy training and controller inference, motivating our limit of at most two assessment reviews per RL rollout.
A broader challenge is efficiently transferring the teacher's preferences when assessment itself requires multimodal interaction with the environment.
In our implementation, front-view images and BEVs visualizations communicate trajectory behavior and spatial relationships more effectively and compactly than exhaustive numerical descriptions, while precise positions and speeds remain accessible through targeted queries.
This observation suggests that review efficiency depends on the selection and representation of evidence exchanged across turns, in addition to the number of review calls.

Failures arise from both trajectory planning and visual generation.
The controller may select incorrect targets or produce inappropriate traffic responses.
Gaussian reconstruction can fail in challenging conditions such as nighttime scenes, while the diffusion model may lose scene context or fail to follow the intended layout.
These failures motivate a future refinement loop that extends trajectory-level review to the final synthesized video. Key challenges include integrating multimodal feedback efficiently and determining whether to revise the trajectory plan or regenerate the video.

\section{Conclusion}
We have introduced \textbf{\method}, an execution-grounded approach to counterfactual traffic-video editing. Instead of asking a video generator to infer how every agent should react, a learned controller makes explicit, revisable intervention decisions that a trajectory solver executes and a individual reviewer checks. This separation supports targeted behavioral changes, preserves unaffected motion, and enables multi-turn policy optimization without rendering videos during training. 
A geometry-conditioned diffusion model then turns accepted trajectories into edited footage, preserving object identity and background continuity while following the prescribed camera trajectory.
Experiments demonstrate improved instruction alignment and end-to-end editing success, especially for behavioral changes that general-purpose video editors struggle to express. 
Limitations include incomplete reconstruction, imperfect semantic assessment, and drift under large viewpoint changes.
Closing the loop with video-level feedback, while retaining efficient trajectory-level verification, is an important direction for future work.

\paragraph{Acknowledgment.}  
This project was supported by NSF
grants 2413161, 2504906, and 2515626; UT Good Systems seed funding; 
gifts from Adobe, Google, and the Chen \& Meng Family Foundation; 
and computing support on the VISTA cluster through the Center for Generative AI (CGAI) and the Texas Advanced Computing Center (TACC) at UT Austin.

{
    \small
    \setlength{\bibsep}{0pt} 
    \bibliographystyle{ieeenat_fullname}
    \bibliography{main}
}

\end{document}



\maketitlesupplementary


\section{Implementation Details of the Behavioral Editing Loop}

\paragraph{Controller prompt construction.}
Each controller input consists of a fixed controller specification, a scene-specific initial observation, and the interaction history up to the current iteration.
The fixed specification defines the controller's responsibilities, registered evidence-query tools and their argument schemas, supported intervention formats, and protocols for assessment and submission.
At each turn, the controller must produce a single, complete JSON action with a concise decision rationale.

The initial observation includes the editing instruction, applicable editing constraints, runtime constraints, a source-scene summary, and visual context.
Editing constraints specify requirements such as preserving existing pedestrian trajectories, coordinating affected vehicles, and restricting interventions to valid observation intervals.
The scene summary provides participant identifiers, categories, physical sizes, observation intervals, initial positions, travel distances, and average speeds.

After each action, the controller's response and the returned query results, solver diagnostics, or independent review feedback are appended to the interaction history.
Execution identifiers link feedback to the corresponding candidate trajectory.
The controller proposes and revises interventions based on scene observations and feedback. External programs generate candidate trajectories and check physical constraints, while an independent reviewer evaluates whether the resulting behavior satisfies the editing instruction and provides feedback to guide further revisions.

\paragraph{Scene observations.}
An earlier implementation exposed map geometry and participant trajectories through structured numerical text. Although this representation provides explicit geometric and motion information, its token cost grows with map complexity, the number of participants, and the number of temporal samples. We therefore combine a textual source-scene summary with windowed BEV observations, while retaining numerical evidence queries for precise inspection.

For a clip of duration $t_{\text{interval}}$, motion is visualized in separate BEV images over temporal segments, alongside an image of the initial scene layout.
For nuScenes dataset~\cite{caesar2020nuscenes}, $t_{\text{interval}}\approx 20\,\text{s}$, and the timeline is divided into four 5-second segments, yielding five BEV images: one showing the initial layout and four showing motion within $[0,5]$, $[5,10]$, $[10,15]$, and $[15,20]$ seconds.
Each BEV shows the map layout and participant trajectories in both a full-scene view and an ego-corridor detail view.
Trajectories are restricted to the selected time window and valid observation intervals, with consistent identifiers and temporal markers.
These BEV images are supplemented with five source front-camera images, providing complementary visual context.

For more details, the map background shows drivable areas, lane polygons, pathways, pedestrian crossings, parking areas, and mapped control boundaries.
The one-second markers and the arrows indicate the temporal progression and the direction of the movement.
Hollow circles mark interval starts, oriented bounding boxes show participant footprints at valid interval endpoints, and crosses mark the last observed positions when observations end within a window.

After an execution produces a candidate trajectory, the controller receives BEV comparisons between the source and edited scenes over the same temporal windows. The front-camera images remain observations of the source scene and are not treated as evidence of the edited outcome.

Token costs are measured over 400 SFT editing tasks covering 290 distinct source scenes.
After preprocessing, BEV image widths range from 224 to 544 pixels and heights from 448 to 1056 pixels.
The Qwen image processor adjusts both dimensions to multiples of 32~\cite{qwen38}.
With $16\times16$ patches and $2\times2$ spatial merging, an image of width $W'$ and height $H'$ contributes
\begin{equation}
N_{\mathrm{visual}}
=
\frac{(H'/16)(W'/16)}{2^2}
=
\frac{H'W'}{1024}
\end{equation}
visual tokens. 
For example, a $384\times640$ BEV image contributes 240 visual tokens.
The five source BEVs contribute an average of $1,199.4$ visual tokens per task. 
Under the same preprocessing settings, source front-camera images are resized from $1600\times900$ to $672\times384$, contributing 252 visual tokens each, or $1,260$ for five images.

The structured text accompanying the five BEVs is tokenized separately.
It includes:
(i) an object correspondence table linking short visual labels, such as \texttt{EGO} and \texttt{V01}, to reversible actor handles, together with each participant's category, physical size, and observation interval;
(ii) image attachment records specifying the input order, reference time, and depicted motion interval of each BEV;
(iii) legends and reading instructions describing category colors, trajectory lines, markers, and panel layouts; and
(iv) other metadata.
Together, this text contributes an average of $4,575.4$ tokens per task.

Each image representation is enclosed by \texttt{<|vision\_start|>} and \texttt{<|vision\_end|>}.
These contribute two image sealing tokens per image and 10 tokens for the five BEVs.
The mean token cost of the BEV representation is therefore
\begin{equation}
\begin{aligned}
\overline{N}_{\mathrm{BEV}}
=&
\overline{N}_{\mathrm{BEV,visual}}
+
\overline{N}_{\mathrm{BEV,text}}
+
10
\\&\approx 5,784.8.
\end{aligned}
\end{equation}

In \cref{tab:sft400_observation_tokens}, we compare the token costs of numerical scene descriptions and BEV observations, using the same Qwen text tokenizer for all textual content.
The numerical representation includes map geometry and participant trajectories sampled every 0.5 seconds, with values rounded to three decimal places (four for heading angles).

Across the same 400 tasks, the BEV representation reduces the mean token cost from $81,692.9$ to $5,784.8$, a $92.9\%$ reduction.
This comparison covers initial scene representations, excluding shared prompt components, front-camera context, and interaction history.
Detailed numerical evidence remains available through on-demand queries.
This compact representation makes multi-turn intervention planning and repair feasible within a limited context budget, enabling practical policy training over complete editing rollouts.

\begin{table}[htbp]
    \centering
    \caption{
        \textbf{Token costs of numerical and BEV scene representations.}
        Results are averaged over 400 SFT editing tasks from 290 source scenes.
    }
    \label{tab:sft400_observation_tokens}
    \small
    \renewcommand{\arraystretch}{1.05}
    
    \begin{adjustbox}{max width=\columnwidth}
    \begin{tabular}{lc}
        \toprule
        Representation Component
        & Mean Tokens per Task \\
        \midrule
    
        Numerical Map Geometry
        & 19,276.4 \\
        Numerical Participant Trajectories
        & 62,416.4 \\
        \textbf{Numerical Representation}
        & \textbf{81,692.9} \\
        \midrule
    
        Five BEV images
        & 1,199.4 \\
        Image Sealing Tokens
        & 10.0 \\
        Accompanying Text
        & 4,575.4 \\
        \textbf{BEV Representation}
        & \textbf{5,784.8} \\
    
        \bottomrule
    \end{tabular}
    \end{adjustbox}
\end{table}

\paragraph{Tool interfaces.}
At each turn, the controller issues one JSON tool invocation with a concise decision summary.
Its tools support evidence acquisition (\texttt{request\_evidence}), plan proposal and repair (\texttt{propose\_intervention} and \texttt{repair\_intervention}), self-assessment (\texttt{assess\_result}), and submission for independent review (\texttt{finish}).
The reviewer shares the evidence-query interface and returns its verdict through \texttt{final\_review}.

\paragraph{Evidence queries.}
Since BEV renderings summarize trajectories visually, we retain an evidence-query interface for numerical details that may be difficult to resolve from images alone. 
This interface provides numerical and geometric information for intervention planning and repair.
Its tools return trajectory samples, motion statistics, pairwise interaction measurements, and map information, including participant positions and speeds, stopping intervals, inter-participant gaps, and lane connectivity.

The controller issues a \texttt{request\_evidence} action containing one or more queries.
Each query specifies a registered tool and its arguments, such as participant identifiers and a time window, with sampling intervals and requested fields configurable where supported.
The backend validates the request, retrieves the corresponding source tracks, stored solver outputs, or map records, and returns structured results with evidence references. Small results are returned directly.
Large query results are stored by the backend and retrieved on demand through \texttt{read\_evidence}, allowing the controller to inspect only the relevant data.

Evidence queries help the controller resolve trajectory overlaps in BEVs, clarify event timing, retrieve lane connectivity, and diagnose failures during planning and repair.
The independent reviewer uses the same interface to supplement BEV comparisons with targeted evidence from specific participants or time intervals, verifying whether the executed behavior satisfies the editing instruction.

\paragraph{Intervention specification and route construction.}
Each intervention plan specifies an editing objective, expected interactions, and edits to individual participants.
Each participant edit includes an instance identifier, an operation, and the relevant time intervals and control parameters.
The controller selects targets and intervention intervals using geometric and temporal evidence, including lane connectivity, relative vehicle positions, crossing trajectories, observed stops, and pedestrian motion.

Motion edits specify speed controls, while route edits specify the spatial path followed by the participant.
For either type of edit to an existing participant, the observed trajectory prefix is preserved before the intervention begins.
To construct a new route, the controller selects a connected sequence of directed map lanes consistent with the requested maneuver.
The route is joined to the preserved prefix and must provide sufficient continuation for the requested behavior.

Vehicle additions specify physical size, initial placement, and motion parameters; pedestrian additions specify a path, departure time, and walking speed.
Deletion removes the selected source instance.

Initial proposals and repairs follow the same plan specification.
The backend executes repairs against the fixed source scene, so each repair supplies a complete replacement plan containing every addition, deletion, and control that should remain active.

\paragraph{Trajectory execution.}
Vehicle motion is represented by a spatial route and temporal progress along it.
For vehicle $i$,
\begin{equation}
p_i(t)=\rho_i(s_i(t)),
\qquad
\dot{s}_i(t)=v_i(t),
\end{equation}
where $\rho_i$ is the planned route parameterized by arc length, and $s_i(t)$ and $v_i(t)$ denote longitudinal progress and speed, respectively.
The controller specifies route and behavioral parameters, while the solver integrates motion to obtain positions and velocities.

At each simulation step, the desired speed is determined by the most restrictive applicable constraint:
\begin{equation}
v_i^{\mathrm{goal}}
=
\min\left\{
\begin{aligned}
&v_i^{\mathrm{behavior}},\;v_i^{\mathrm{curvature}},\;v_i^{\mathrm{following}},\\
&v_i^{\mathrm{crossing}},\;v_i^{\mathrm{pedestrian}},\;v_i^{\mathrm{stop}}
\end{aligned}
\right\}.
\end{equation}
The behavioral term incorporates the requested speed profile and applicable speed limits.
The remaining terms account for route curvature, leading vehicles, crossing traffic, pedestrian occupancy, and stopping requirements.
The minimum is taken over applicable constraints.
Stopping requirements include observed stops to be preserved and explicitly specified stopping behavior.

Motion is integrated on a $0.1$-second time grid that explicitly includes the recording endpoint, with bounds on acceleration and its rate of change.
Recorded body orientation is retained along preserved route segments and joined continuously to the new route orientation when the spatial route changes.

\paragraph{Execution feedback and semantic assessment.}
External checks evaluate collisions, road support, motion bounds, and consistency with source observations.
Feedback distinguishes invalid requests, execution failures, and unresolved evidence.
When available, failure reports identify the involved actors, time intervals, locations, and relevant measurements.

Through \texttt{assess\_result}, the controller records a verdict of \texttt{pass}, \texttt{fail}, or \texttt{unknown} for each requirement, with passing judgments supported by evidence references from the current execution.
Assessment checks realized behavior and event order, such as yielding to a crossing pedestrian and resuming after the path clears.
During teacher-data collection, an independent reviewer further verifies instruction alignment before acceptance.

Acceptance requires the latest execution to pass the programmed checks and receive a current passing semantic assessment, with all required external evidence obtained.
Each new intervention invalidates prior approval, while earlier executions remain available for diagnosis.
Rejected submissions return diagnostic feedback for further queries or repairs.
Collection episodes are limited to 24 controller turns; abstentions and budget exhaustion are recorded as unsuccessful outcomes.

\newpage
\newcommand{\suppwide}[1]{\twocolumn[{#1\par\vspace{8pt}}]}
\raggedbottom

\suppwide{%
\section{An Example of the Editing Loop}
\label{sec:rollout-example}

This section traces the rollout behind the main-paper teaser through three executed candidates (A--C) and one request rejected before simulation. It distinguishes request validity, physical feasibility, and independent semantic acceptance. The \emph{lead car} denotes the added vehicle; V07 is the recorded vehicle following ego. The clip ends at $t_\text{interval}\approx20$\,s.

\begin{minipage}{\textwidth}
    \captionsetup{hypcap=false}
    \centering
    \includegraphics[width=0.94\textwidth]{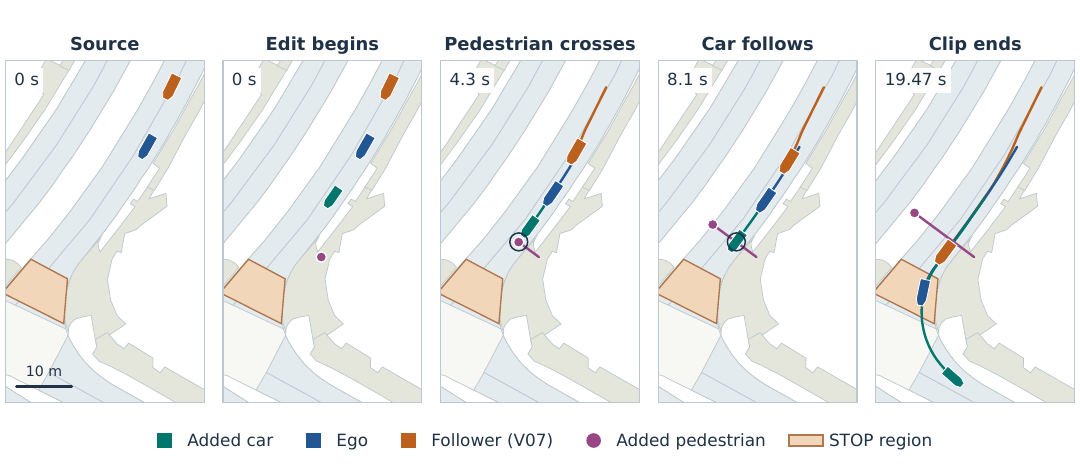}

    \captionof{figure}{
        Source scene and accepted candidate C in bird's-eye view.
        The first two panels show the same instant.
        Lines trace the four participants up to each displayed time.
        The ring marks the crossing point, reached by the pedestrian
        at 4.3\,s and the car at 8.1\,s.
        The shaded STOP region lies farther along the approach.
    }
    \label{fig:0960-crossing-bev}
\end{minipage}

}

\subsection{Task and source-scene evidence}
\label{sec:rollout-source}

The controller receives the editing instruction:
\noindent\textit{Add a moving car ahead of ego and a pedestrian crossing from the roadside.}

The short instruction does not explicitly specify the intended interaction sequence: the lead car should yield to the pedestrian and resume, with ego and V07 responding in sequence and maintaining safe gaps. Applicable task rules also require preserving recorded pedestrian tracks, yielding to existing pedestrians, obeying traffic controls, and respecting valid observation intervals. The pedestrian crossing and mapped STOP are distinct events along the same approach (Fig.~\ref{fig:0960-crossing-bev}).

\begin{figure}[H]
    \centering
    \includegraphics[width=0.78\linewidth]{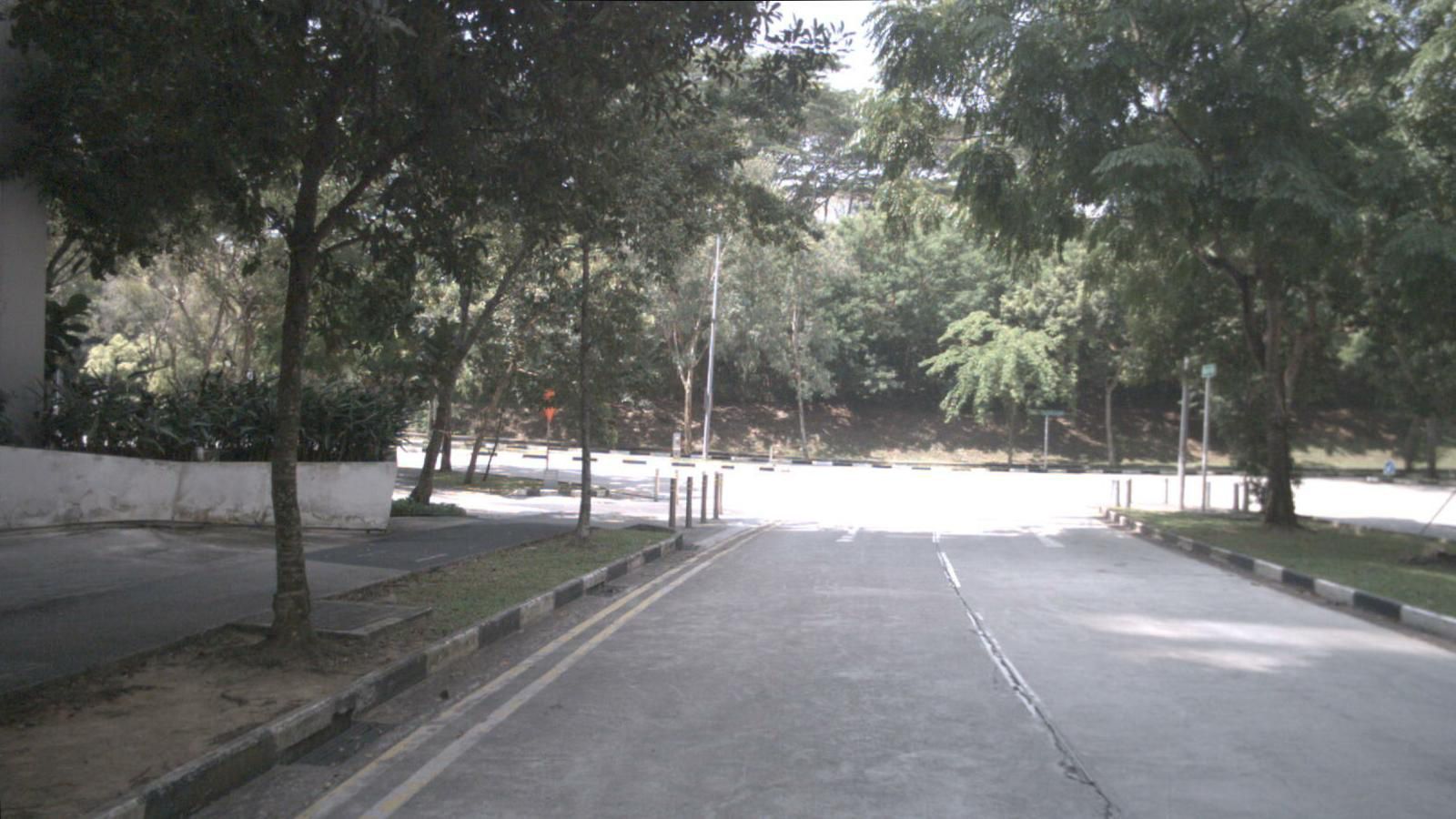}
    \caption{
        Original front-camera frame at 0\,s.
    }
    \label{fig:0960-camera}
\end{figure}

\paragraph{Establish the route and crossing site (T01).}
The controller starts with five source BEVs and five front-camera frames (Fig.~\ref{fig:0960-camera}). A \texttt{route\_options} query returns one left-turn route of length 103.874\,m. A \texttt{traffic\_controls} query returns eight mapped control records and a source ego stop during 10.2--11.6\,s at route progress 30.953\,m. Source ego travels approximately 66.7\,m over the clip.

A \texttt{map\_region} query within 25\,m of $(875,1452)$ returns five lane polygons, six walkways, one drivable area, and no marked crossings. The pedestrian is placed on a roadside path. A \texttt{source\_tracks} query returns nine samples per vehicle; ego and V07 are already moving at 4.366 and 4.228\,m/s at 0\,s.

\paragraph{Identify the affected follower (T02).}
The \texttt{lane\_graph} query confirms the three selected lanes are connected. The \texttt{nearby\_actors} query finds six participants within 25\,m of ego during 0--12\,s, including V07, whose closest center-to-center distance to ego is 6.768\,m at 11.8\,s. Over the full source clip, \texttt{source\_pair\_interaction} reports a minimum footprint gap of 1.752\,m at 11.7\,s. V07 is therefore included in the coordinated response.

\suppwide{%
\subsection{From proposal to accepted repair}
\label{sec:rollout-repairs}
Figure~\ref{fig:0960-speeds} compares the three executions. Tables~\ref{tab:0960-plans} and~\ref{tab:0960-turns} give their complete plans and tool sequence. Each repair is executed against the original scene and retains all intended participants and controls.

\begin{minipage}{\textwidth}
    \captionsetup{hypcap=false}
    \centering
    \includegraphics[width=0.88\textwidth]{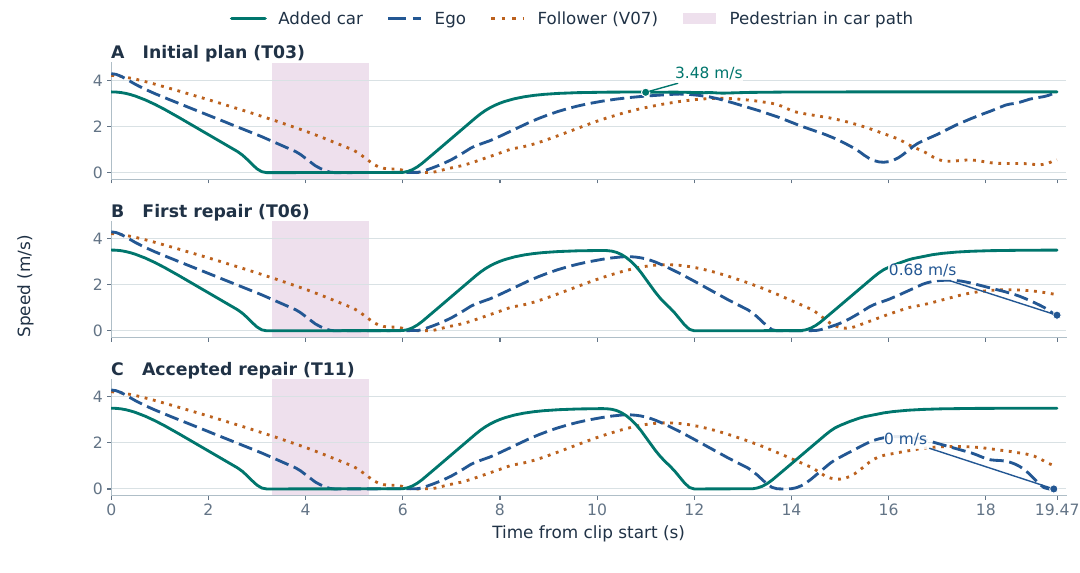}
    \captionof{figure}{
        Realized speeds from planar positions on the solver grid.
        Shading marks pedestrian occupancy (3.3--5.3\,s).
        Dots mark the lead car at the STOP in A, ego still moving at B's endpoint,
        and ego stopped at 19.4\,s in C.
    }
    \label{fig:0960-speeds}
\end{minipage}

}

\paragraph{Candidate A: initial proposal (T03--T05).}
The controller adds the lead car 11\,m ahead along ego's route at 3.5\,m/s. The pedestrian departs at 0.3\,s at 1.4\,m/s. Ego and V07 use observed speed targets and can slow in response to traffic. A passes the physical checks: the lead car yields, ego and V07 queue, and all three resume. However, the lead car passes the source stopping location at 3.48\,m/s at 11\,s (Fig.~\ref{fig:0960-speeds}A). The controller records \emph{fail} through \texttt{assess\_result}.

\paragraph{Candidate B: first repair (T06--T09).}
The controller retains both participants and adds a zero-speed target for the lead car during 10--14\,s. B passes the physical checks; the lead car stops near the recorded stopping location and resumes. After checking tracks and gaps, the controller records \emph{pass} at T08 and submits B through \texttt{finish} at T09. Independent review finds that ego waits upstream but still moves at 0.676\,m/s at the endpoint (Fig.~\ref{fig:0960-speeds}B). Because the STOP annotation covers an area, the reviewer cannot establish whether the upstream wait satisfies the control and returns \emph{unknown}.

\paragraph{Candidate C: accepted repair (T10--T14).}
The controller advances the lead car's release from 14 to 13\,s and requests a zero-speed target for ego from 18\,s onward. The backend rejects the 0.4\,s ramp at T10 before simulation; resubmission with a 1.0\,s ramp at T11 produces C. The rejected request has no trajectory or speed curve. C passes the physical checks. After querying its tracks and gaps and confirming ego's stop near the source stopping position, the controller records \emph{pass} and submits C. Independent review returns \emph{pass}, completing the episode (Sec.~\ref{sec:rollout-review}).

\paragraph{Matched gap queries (T04, T07, T12).}
The controller repeats \texttt{pair\_interaction} queries for the lead car and pedestrian during 0--12\,s and both following pairs over $[0,t_\text{interval}]$. Table~\ref{tab:0960-gaps} gives the sampled footprint minima. Positive gaps support physical feasibility; STOP compliance requires the separate track and control evidence below.

\begin{table}[H]
    \centering
    \caption{
        Minimum distance between sampled footprints (m).
        The three columns use the same actors and query windows.
    }
    \label{tab:0960-gaps}

    \small
    \setlength{\tabcolsep}{4pt}
    \renewcommand{\arraystretch}{1.15}

    \begin{tabular}{@{}lrrr@{}}
        \toprule
        \textbf{Pair}
        & \textbf{A (T04)}
        & \textbf{B (T07)}
        & \textbf{C (T12)} \\
        \midrule

        Lead car / pedestrian
        & 0.854 & 0.854 & 0.854 \\

        Ego / lead car
        & 2.658 & 2.278 & 2.311 \\

        V07 / ego
        & 2.614 & 2.614 & 2.614 \\

        \bottomrule
    \end{tabular}
\end{table}

\suppwide{\begin{minipage}{\textwidth}
    \captionsetup{hypcap=false}
    \centering
    \captionof{table}{
        Arguments of \texttt{propose\_intervention} (T03) and
        \texttt{repair\_intervention} (T06, T10, T11).
        Each column describes a complete plan executed from the
        original scene if valid.
        $E=19.465634$\,s is the clip endpoint.
        Speeds are in m/s and ramp durations in seconds.
    }
    \label{tab:0960-plans}

    \small
    \setlength{\tabcolsep}{4pt}
    \renewcommand{\arraystretch}{1.18}

    \begin{tabular}{@{}
        >{\raggedright\arraybackslash}p{0.16\textwidth}
        *{3}{
            >{\raggedright\arraybackslash}
            p{\dimexpr0.28\textwidth-2\tabcolsep\relax}
        }
        @{}}
        \toprule
        \textbf{Actor / field}
        & \textbf{T03: propose A}
        & \textbf{T06: repair to B}
        & \textbf{T10 / T11: repair to C} \\
        \midrule

        Add car &
        \multicolumn{3}{>{\raggedright\arraybackslash}p{\dimexpr0.84\textwidth-2\tabcolsep\relax}@{}}{All plans: dimensions $(w,l,h)=(1.8,4.3,1.5)$\,m, anchored to ego at route progress $+11$\,m, initial speed $3.5$. Follow the three connected left-turn lanes returned at T01.} \\
        
        Car speed target 
        & $[0,E]$: $3.5$, ramp $1$. 
        & $[0,10]$: $3.5$, ramp $1$.\newline $[10,14]$: $0$, ramp $1.2$.\newline $[14,E]$: $3.5$, ramp $1.5$. 
        & $[0,10]$: $3.5$, ramp $1$.\newline $[10,13]$: $0$, ramp $1.2$.\newline $[13,E]$: $3.5$, ramp $1.5$. \\
        
        Add pedestrian & 
        \multicolumn{3}{>{\raggedright\arraybackslash}p{\dimexpr0.84\textwidth-2\tabcolsep\relax}@{}}{All plans: $[0,E]$, dimensions $(0.65,0.65,1.75)$\,m. Walk from $(873.8,1443.4,0)$ to $(863.0,1451.4,0)$\,m in world coordinates, departing at $0.3$\,s with cruise speed $1.4$.} \\
        
        Ego motion 
        & Observed speed profile over $[0,E]$, ramp $1$. 
        & Observed speed profile over $[0,E]$, ramp $1$. 
        & Observed over $[0,18]$, ramp $1$. Then target $0$ over $[18,E]$. Final ramp $0.4$ at T10, $1$ at T11. \\
        
        V07 motion & 
        \multicolumn{3}{>{\raggedright\arraybackslash}p{\dimexpr0.84\textwidth-2\tabcolsep\relax}@{}}{All plans: observed speed profile over $[0,E]$, ramp $1$. Ego and V07 can react to traffic.} \\
        
        Backend return 
        & \yes{} Executed A. Physical checks passed. 
        & \yes{} Executed B. Physical checks passed. 
        & \nope{} T10: invalid ramp, no trajectory. \yes{} T11: executed C, physical checks passed. \\

        \bottomrule
    \end{tabular}
\end{minipage}
}

\begin{table}[H]
    \centering
    \caption{
        Tool calls in chronological order.
        T denotes a controller turn.
        Each submission opens a separate reviewer sequence, R1--R4.
        A single evidence request can contain several queries.
    }
    \label{tab:0960-turns}

    \small
    \setlength{\tabcolsep}{4pt}
    \renewcommand{\arraystretch}{1.14}

    \begin{tabular}{@{}
        p{0.15\columnwidth}
        >{\raggedright\arraybackslash}
        p{\dimexpr0.85\columnwidth-2\tabcolsep\relax}
        @{}}
        \toprule
        \textbf{Turn} & \textbf{Tool and outcome} \\
        \midrule
        T01--02 & \texttt{request\_evidence} --- inspect the source.\\
        T03 & \texttt{propose\_intervention} --- execute A.\\
        T04 & \texttt{request\_evidence} --- check crossing and STOP.\\
        T05 & \texttt{assess\_result} --- \nope{} Fail on lead-car STOP.\\
        T06 & \texttt{repair\_intervention} --- execute B.\\
        T07 & \texttt{request\_evidence} --- check B's stops and gaps.\\
        T08--09 & \texttt{assess\_result} --- \yes{} Pass. \texttt{finish} --- submit B.\\
        \midrule
        R1--3 & \texttt{request\_evidence} --- inspect B and source.\\
        R4 & \texttt{final\_review} --- \unclear{} Unknown on ego's STOP.\\
        \midrule
        T10 & \texttt{repair\_intervention} --- \nope{} Ramp rejected.\\
        T11 & \texttt{repair\_intervention} --- execute C.\\
        T12 & \texttt{request\_evidence} --- check C's tracks and gaps.\\
        T13--14 & \texttt{assess\_result} --- \yes{} Pass. \texttt{finish} --- submit C.\\
        \midrule
        R1--3 & \texttt{request\_evidence} --- inspect C and source.\\
        R4 & \texttt{final\_review} --- \yes{} Pass.\\
        \bottomrule
    \end{tabular}
\end{table}

\newpage 

\subsection{Independent review and acceptance}
\label{sec:rollout-review}

Each submission opens a new reviewer sequence, R1--R4. The reviewer acquires its own evidence through \texttt{request\_evidence} and returns criterion-level judgments through \texttt{final\_review}. Table~\ref{tab:0960-review} compares all 13 recorded criteria: B receives 12 passes and one unknown, whereas C passes all 13.

\paragraph{Review of B: an upstream wait is insufficient evidence.}
At R1, \texttt{trajectory\_statistics} shows that ego and V07 travel 35.60 and 19.10\,m less than in the source, respectively. A \texttt{pair\_interaction} query places the pedestrian in the lead car's path during 3.3--5.3\,s, and \texttt{traffic\_controls} retrieves the mapped controls and source stopping interval.

At R2, \texttt{actual\_tracks} samples ego and V07 from 8\,s to $t_\text{interval}$ at 0.5\,s spacing. Ego is stationary upstream at $(868.036,1443.489)$\,m at 14\,s, but its endpoint speed is 0.676\,m/s. At R3, \texttt{map\_region} within 20\,m of $(865,1439)$ returns six lane polygons and four walkways, while \texttt{source\_tracks} over 9.5--12\,s locates source ego near $(864.682,1437.671)$\,m at 11\,s. At R4, the reviewer marks ego's STOP compliance \emph{unknown}: the queueing stop and subsequent motion do not clearly establish a stop at the control.

\paragraph{Protocol and provenance.}
The tables present the archived episode using the current controller and reviewer tool interfaces. Trajectories, measurements, and verdicts are taken from that episode; Table~\ref{tab:0960-review} lists the criteria actually judged.

\suppwide{\begin{minipage}{\textwidth}
    \captionsetup{hypcap=false}
    \centering
    \captionof{table}{
        All 13 criteria returned by \texttt{final\_review},
        in their recorded order.
        The first four come from the editing instruction
        and the remaining nine from the task rules.
        \yes{} denotes pass and \unclear{} denotes unknown.
    }
    \label{tab:0960-review}

    \small
    \setlength{\tabcolsep}{4pt}
    \renewcommand{\arraystretch}{1.10}

    \begin{tabular}{@{}
        >{\raggedright\arraybackslash}p{0.24\textwidth}
        >{\centering\arraybackslash}p{0.08\textwidth}
        >{\centering\arraybackslash}p{0.06\textwidth}
        >{\raggedright\arraybackslash}
        p{\dimexpr0.62\textwidth-6\tabcolsep\relax}
        @{}}
        \toprule
        \textbf{Reviewer criterion}
        & \textbf{B}
        & \textbf{C}
        & \textbf{Evidence cited in the reviews} \\
        \midrule

        Place both new participants & \yes & \yes & The moving lead car starts ahead of ego; the pedestrian starts roadside and reaches the crossing point first. \\
        
        Yield, resume, respond in order & \yes & \yes & First sampled stops: lead car at 3.0\,s, ego at 4.2\,s, and V07 at 5.5\,s. All resume after queuing. \\
        
        Adapt traffic and preserve pedestrians & \yes & \yes & Ego and V07 maintain positive gaps; all ten recorded pedestrian tracks and validity masks are preserved. No collisions are found. \\
        
        Traffic controls and observation limits & \unclear & \yes & B: ego waits upstream but ends at 0.676\,m/s. C: ego rests near the recorded STOP. Both preserve observation support. \\

        \midrule
        
        Construction and road layout & \yes & \yes & Barriers remain outside the edited corridor; the road stays traversable. \\
        
        Parking-gate state & \yes & \yes & The inventory and BEVs show no parking-exit gate on this approach. \\
        
        Intersection turn & \yes & \yes & Ego follows the source approach, without an alternate exit or U-turn. \\
        
        Affected vehicles & \yes & \yes & Ego and V07 respond; the roadside motorcycle and bicycle have no conflict requiring a response. \\
        
        Pedestrian crossing site & \yes & \yes & The pedestrian starts on an accessible roadside and crosses continuously over the saved samples. \\
        
        Source ego motion & \yes & \yes & Source ego travels about 66.7\,m through the approach and turn. \\
        
        Target observation intervals & \yes & \yes & Ego and V07 each have 196 valid execution samples within source support. \\
        
        Stop-and-resume behavior & \yes & \yes & The lead car waits while the pedestrian occupies its path and proceeds after clearance. \\
        
        Space for the added vehicle & \yes & \yes & The $1.8\times4.3$\,m car footprint fits the approach and follows the supported route into the bend. \\

        \midrule

        \textbf{Overall verdict}
        & \textbf{Unknown}
        & \textbf{Pass}
        & \textbf{B: 12 pass, 1 unknown.\quad C: 13 pass.} \\

        \bottomrule
    \end{tabular}
\end{minipage}
}

\paragraph{Review of C: distinguish yielding from the control stop.}
At R1, the reviewer repeats the same three queries for C or the source map. Ego and V07 now travel 35.05 and 17.84\,m less than in the source, respectively. The lead car again waits for the pedestrian to clear its path. The applicable mapped controls include the STOP sign and the turn stop.

At R2, separate \texttt{actual\_tracks} queries sample the lead car during 8--14\,s and ego from 13\,s to $t_\text{interval}$, both at 0.2\,s spacing. The lead car holds at $(864.785,1437.196)$\,m during 12--13\,s and then resumes. Ego reaches $(864.502,1436.966)$\,m by 19.2\,s, with zero reported speed at 19.4\,s and at $t_\text{interval}$. At R3, \texttt{source\_tracks} returns six reference samples during 9--12\,s. Together, these measurements locate the vehicles' separate control stops near the source stopping position on the mapped approach.

The reviewer also verifies the interaction sequence: the lead car, ego, and V07 first meet its sampled stop criterion at 3.0, 4.2, and 5.5\,s, respectively, and the pedestrian clears the path between 5.3 and 5.4\,s. All ten recorded pedestrian tracks and their validity masks are preserved, and the footprint check finds no collisions. At R4, the reviewer marks the traffic-control criterion \emph{pass}; with all criteria passed, the pending submission returns \texttt{finished}.

\section{Gaussian Reconstruction and VACE Reference Videos}
\label{sec:gaussian-reconstruction}

We reconstruct the background and tracked participants separately to render reference videos with controlled source coverage and participant visibility.

\begin{figure*}[t]
  \centering
  \includegraphics[width=\textwidth]{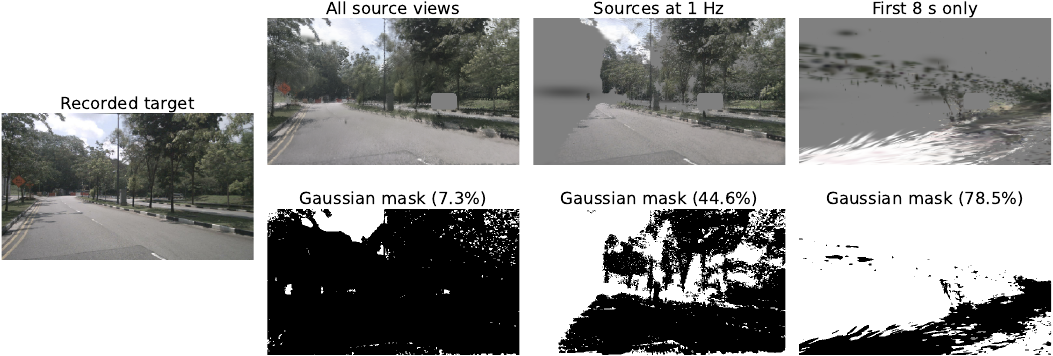}
  \caption{Gaussian background coverage at $t=16$\,s in \texttt{scene-0960}. The recorded target is at left. Each column to its right pairs the Gaussian reference RGB with the background mask computed before object edits. White marks pixels classified as unsupported background or sky. Black marks supported background. The full, 1\,Hz, and first-half reconstructions use 79, 17, and 32 source frames, respectively, at $518\times294$ pixels. White pixels occupy 7.3\%, 44.6\%, and 78.5\% of this target view. The first-half reconstruction has the largest uncovered region because its last source view precedes the target by eight seconds.}
  \label{fig:gaussian-training-reference}
\end{figure*}

\paragraph{Feed-forward reconstruction and metric alignment.}
We apply the pretrained nuScenes checkpoint of DGGT~\cite{chen2026dggt} to the selected front-camera images to predict camera parameters, depth and confidence, dynamic probabilities, and Gaussian attributes. We align the predicted camera poses to the calibrated nuScenes poses with a single similarity transform. When camera motion is insufficient to recover scale, we use the median ratio of static LiDAR depth to predicted depth. We then back-project the rescaled depths along calibrated camera rays and rotate the Gaussian axes into the aligned coordinate frame.

\paragraph{Foreground masks and background filtering.}
Projected 3D boxes prompt SAM~2~\cite{ravi2025sam} to obtain instance masks. Background reconstruction excludes these masks with a one-pixel margin and pixels with dynamic probability above 0.5. For depths between 1 and 80\,m, we require agreement with at least one of up to 12 neighboring source views.

\paragraph{Gaussian initialization and refinement.}
For each participant observation, we shift the masked depths by a common offset and clip them to the camera-ray segments inside its 3D box. The resulting Gaussians are stored in instance-local coordinates. We initialize one Gaussian per occupied 8\,cm background voxel and 2.5\,cm object voxel, selecting the candidate with the highest opacity. Object sampling is performed separately for each instance and observation.

With camera calibration fixed, we use Adam to optimize Gaussian centers, scales, rotations, colors, and opacities. The background receives 600 updates using RGB $L_1$ and $1-\mathrm{SSIM}$ losses weighted by 0.8 and 0.2, excluding foreground pixels, with weak regularization on center and log-scale changes. Each accepted object observation receives 40 updates using RGB $L_1$ within its silhouette, opacity--silhouette $L_1$ over the crop (weight 0.3), and squared displacement from the initial centers (weight 0.01).

\paragraph{Tracked object rendering.}
At each target timestamp, we select the nearest available observation of each participant and transform its refined local Gaussians using the tracked pose. The background remains fixed, while participants can be moved or omitted independently.

\paragraph{Sparsification.}
For the controlled dense--sparse comparison, we instead retain all valid Gaussians during initialization and refinement, then voxelize the optimized background and each object observation separately at 8\,cm and 2.5\,cm, respectively. Each voxel retains the Gaussian with the highest final opacity and its optimized attributes. The dense and sparse renderings therefore share source views, alignment, optimization, and object observations. Across 20 paired scenes, sparsification retains 74.00 million of 179.31 million background Gaussians (41.3\%) and 11.84 million of 13.28 million object Gaussians (89.2\%, summed over instance observations).

\paragraph{Source-view selection.}
Each training example has three reference variants (Fig.~\ref{fig:gaussian-training-reference}): \emph{full}, using all sampled source views; \emph{sparse-view}, using the nearest available frame at one-second intervals over the 16-second clip; and \emph{first-half}, using only observations from the first eight seconds. Source views are selected before DGGT inference and photometric refinement, separately from spatial Gaussian sparsification. All three reconstructions are rendered at the same 49 target timestamps over the full clip at $832\times480$ resolution, including timestamps beyond the first-half source interval.

\paragraph{Reference video and generation mask.}
For each clip, we sample four partitions of participants into retained and reference-removed sets, balancing removals across vehicles and pedestrians when possible. Selections may repeat when few eligible participants are visible. Each partition is fixed across timestamps and reference variants. We jointly render the background and retained participants at each target camera pose, including any visible surfaces behind omitted participants.

The generation mask combines rendered opacity, local coverage, and depth confidence, with a separate road-surface coverage test. It marks unsupported background, sky, and visible footprints of reference-removed participants for synthesis. Sky labels are obtained from segmentation of the recorded frames during training. For visible vehicles omitted from the reference or lacking a reconstruction, we form coarse polygons around their visible footprints and projected boxes with 16--48 pixel margins. These regions are filled with neutral gray (RGB 128) and marked for synthesis, excluding visible surfaces of retained participants. The stored mask values 255 and 0 correspond to synthesis ($M=1$) and preservation ($M=0$), respectively.

The recorded RGB target and projected boxes retain all participants, and the HD map is unchanged.

\paragraph{Conditioning inputs.}
We render category-colored 3D boxes and the HD map in the front-camera view at the target timestamps. A rendered camera lattice encodes camera motion relative to the first frame. The geometry and camera-lattice videos are encoded by the frozen video VAE and mapped into the VACE conditioning space through separate trainable projections. For each reconstructed participant, five rendered views provide instance-indexed appearance tokens. Attention is restricted by participant identity and projected box regions. The appearance branch uses eight heads with a total dimension of 1,024 and injects features at eight layers. These conditions are shared across reference variants and participant partitions.

Across 1,330 clips from 665 nuScenes training scenes, the participant partitions yield 5,320 training examples with 15,960 reference-video/mask pairs in total.

\section{Training setup}
\label{sec:editing-controller-training}

We train the editing controller by supervised fine-tuning (SFT) followed by reinforcement learning (RL). The video generator is fine-tuned separately with a video reconstruction objective.

\subsection{Collecting editing demonstrations}

\paragraph{Task construction.}
We construct scene--instruction pairs from recorded nuScenes scenes in our training partition~\cite{caesar2020nuscenes}, covering participant addition, vehicle removal, and ego-route changes. Addition tasks introduce moving participants, optionally with a pedestrian crossing that requires yielding and resumption. Removal tasks require traffic to adapt to the absence of a lead, adjacent, or crossing vehicle. Route changes preserve ego's approach and require yielding to conflicting traffic at the specified junction. Instructions identify the requested edit; the teacher determines intervention timing and control parameters through tool use.

\paragraph{Rollout collection.}
We use \textit{GPT-6-Astra}~\cite{OpenAI2026Gpt6Astra} as the teacher controller and independent reviewer. The teacher uses the scene summaries, BEVs, front-camera images, and tool interfaces described above. We retain rollouts whose submitted execution passes the physical and source-preservation checks, independent collision rechecking, and independent instruction-alignment review. The corpus contains 400 accepted tasks from 290 scenes: 134 additions, 133 removals, and 133 route changes.

\paragraph{Supervision targets.}
Each example pairs the available observation and interaction history with the teacher's next JSON action, preserving image input order. Failed plans and their feedback remain as context but are excluded from intervention targets. The 400 accepted interventions comprise 209 initial proposals and 191 repairs. The remaining targets are 1,657 evidence requests, 402 self-assessments (401 passes and one failure), and 400 \texttt{finish} actions, giving 2,859 supervised decisions.

\subsection{Supervised fine-tuning}

\paragraph{Model and objective.}
We initialize the controller from \textit{Qwen3.8-27B}~\cite{qwen38} and minimize next-token cross-entropy on the target response. All context tokens, including prior actions, tool results, reviewer feedback, and images, are masked from the loss. Each example contains ten images. Sequence lengths range from 12,978 to 109,093 tokens (median 42,258), while the median target response contains 171 tokens. We retain the full interaction history within a 131,072-token context, group examples by length, and compute vocabulary logits only at supervised positions.

We use QLoRA~\cite{hu2021lora,dettmers2023qlora} with 4-bit NF4 base weights, double quantization, and BF16 computation. Rank-64 LoRA adapters ($\alpha=128$, dropout 0.05) are applied to attention and feed-forward projections in the language backbone, including linear-attention projections. The vision encoder and visual projection layer remain frozen during both SFT and RL.

We train on $8\times$ NVIDIA H100 GPUs with one example per GPU and a global batch size of eight. We use paged AdamW with 8-bit optimizer states, a peak learning rate of $5\times10^{-5}$, gradient checkpointing, CPU activation offloading, and FlashAttention-2~\cite{dao2024flashattention}. The step-2,000 checkpoint is merged into the BF16 base model to initialize RL.

\subsection{Reinforcement Learning}

\paragraph{Task pool and sampling.}
We select the lowest-scoring tasks within each edit category from 300 candidates, obtaining 100 RL tasks across 91 scenes: 34 additions, 33 removals, and 33 route changes. The tasks are disjoint from SFT, although 56 source scenes are shared. Each update samples eight active tasks and generates 16 on-policy rollouts per task. A task is removed from the sampling pool once all 16 rollouts in a group are independently accepted. Training comprises 50 updates and 6,400 rollouts.

\paragraph{Rollout budgets and review.}
Each RL rollout allows at most $\tau_{\mathrm{RL}}=16$ controller turns, a 128K-token context, and two independent reviews. The \textit{GPT-6-Astra} reviewer uses the \texttt{high} reasoning-effort setting. The \texttt{finish} action submits the current execution: a passing review ends the rollout, while an unsuccessful review provides feedback for further repair within the remaining budget. If the budget expires before the first review, a terminal review may score the latest executed candidate for partial credit without changing the unsuccessful episode outcome. Infrastructure failures are excluded from behavioral scoring.

\paragraph{Reward.}
Following the main paper, let $c(S,u,R)$ be the fraction of applicable checks passed by the scored execution in rollout $R$. The checks cover physical feasibility, required external evidence, independent collision rechecking, source preservation, and task-specific semantic criteria fixed before sampling. Checks have equal weight: verified passes score one; failures, unresolved judgments, and unperformed checks score zero. Inapplicable checks are excluded. For an eligible, scored rollout, the reward is
\begin{equation}
 r(R) = c(S,u,R)\left(1-\lambda\frac{T(R)}{\tau_{\mathrm{RL}}}\right),
 \label{eq:editing-training-reward}
\end{equation}
where $T(R)$ counts controller turns and $\lambda=0.2$ throughout training. Each action counts once, including batched evidence queries, repairs, invalid calls, and submissions; reviewer turns do not contribute to $T(R)$. A rollout passing all applicable checks in eight turns receives a reward of $0.90$. Rollouts without trajectories receive zero reward, as do token-budget overruns unless a terminal review scores the execution.

\paragraph{Policy optimization.}
We use group relative policy optimization (GRPO)~\cite{shao2024deepseekmath}. For $G=16$ rollouts of the same task, let $r_i=r(R_i)$. The standardized advantage is
\begin{equation}
 A_i = \frac{r_i-\operatorname{mean}_{j}(r_j)}
 {\operatorname{std}_{j}(r_j)+\epsilon}.
 \label{eq:editing-training-advantage}
\end{equation}
Each rollout's advantage is applied to all controller-generated tokens; observations, tool results, and reviewer messages are masked. We average the loss over generated tokens within each rollout and then equally over the 128 rollouts, avoiding weighting by sequence length. Each batch yields one optimizer update. The probability-ratio clipping interval is $[0.8,1.2]$, with no entropy bonus or KL penalty.

We train rank-64 language adapters ($\alpha=128$) on the merged SFT model using AdamW with a constant learning rate of $2\times10^{-6}$, $(\beta_1,\beta_2)=(0.9,0.999)$, weight decay 0.01, and gradient-norm clipping at 1.0. We use VeRL~\cite{sheng2025hybridflow} for policy training and SGLang~\cite{zheng2024sglang} for rollout generation on $8\times$ NVIDIA H100 GPUs. Rollout generation uses two replicas, each with four-way tensor parallelism (TP$=4$). Policy training uses two-way sequence parallelism (SP$=2$) and four-way data parallelism (DP$=4$).

\subsection{Video Generator Training}
\label{sec:vace-video-training}

\paragraph{Training data and sampling.}
We fine-tune \textit{Wan2.1 VACE-14B}~\cite{jiang2025vace} on the reconstruction examples described in Sec.~\ref{sec:gaussian-reconstruction}, sampling one reference-video/mask variant uniformly for each example.

\paragraph{Objective.}
At each sampled diffusion timestep, we corrupt the target video latent with Gaussian noise and predict the flow-matching target. We downsample the generation mask $M$ to the latent grid and weight the squared prediction error by 5 where $M=1$ and 1 where $M=0$. The loss is normalized by the sum of latent-element weights and scaled by the flow scheduler's timestep weight.

\paragraph{Optimization.}
We train the two conditioning projections, the appearance branch, and rank-16 LoRA adapters ($\alpha=16$) on VACE attention and feed-forward projections, totaling 116.1 million trainable parameters. All other pretrained parameters remain frozen. Training uses BF16 and AdamW on $16\times$ NVIDIA H100 GPUs, with one clip per GPU and a global batch size of 16. The learning rate increases linearly to $10^{-4}$ over 5,000 updates and then remains constant. Weight decay is 0.01, and the gradient-norm clipping threshold is 1.0. We train for 20,000 steps.

\section{Evaluation Metrics}
\label{sec:evaluation-metrics}

Trajectory editing is evaluated by reviewer-based instruction alignment, human success rate, newly introduced collision and off-road rates (CR and OR), following time-to-collision (TTC)~\cite{dauner2024navsim}, and controller cost in turns and tokens.

For video evaluation, we assess image quality using FID~\cite{heusel2017gans}, CLIP-IQA+~\cite{wang2023exploring}, and MUSIQ~\cite{ke2021musiq}; video quality using FVD~\cite{unterthiner2018towards} and $\mathrm{CLIP}^{\mathrm{temp}}$~\cite{li2026spvc,bai2025recammaster}; object consistency using MAD~\cite{zhang2026towards} and NTA-IoU~\cite{zhao2025drivedreamer4d}; background preservation using BAS~\cite{wang2026horizonforge}; and 3D consistency using WorldScore-3D~\cite{duan2025worldscore}. Additional diagnostics include DOVER technical and aesthetic quality~\cite{wu2023exploring}, DINO structure distance~\cite{li2025five,he2026langdrivectrl,caron2021emerging}, NTL-IoU~\cite{zhao2025drivedreamer4d} for lane alignment, and camera rotation error, ADE, and FDE~\cite{teed2021droid}. 

End-to-end editing is also evaluated by human judgments of instruction alignment.

\subsection{Instruction Alignment and Traffic Realism}

\paragraph{Instruction alignment and human success ($\uparrow$).}
The trajectory evaluation uses the fixed set of $N=120$ tasks reported in the main paper. For task $i$ and rollout $r$, let $q_{ir}$ be the fraction of applicable criteria passed by the independent reviewer. Failed inference and rollouts without trajectories receive zero. The best-of-$R$ alignment score is
\begin{equation}
 Q@R=\frac{1}{N}\sum_{i=1}^{N}\max_{r\le R}q_{ir}.
\end{equation}
Tasks contribute equally, regardless of rubric length, and evaluation applies no round penalty. Human success is the fraction of edits judged to satisfy the instruction. Annotators inspect source and edited BEV trajectories for trajectory editing, and source and generated RGB videos for end-to-end editing.

\paragraph{Collision rate and off-road rate ($\downarrow$).}
CR and OR count \emph{new} violations introduced by an edit relative to the source. CR is the fraction of rollouts with a new footprint-overlap collision involving an edited moving participant; at least one participant in the pair must be a vehicle. OR is the fraction with a new off-road event involving an edited moving vehicle. Violations involving added participants count as new. Checks are restricted to valid observation intervals. Both rates are averaged across evaluated rollouts.

\paragraph{Following time-to-collision (TTC, $\uparrow$).}
For a following pair, let $g$ be the bumper-to-bumper gap and $c$ the relative closing speed. TTC estimates the time until contact if the current relative motion continues~\cite{dauner2024navsim}:
\begin{equation}
 \tau=\begin{cases}
 \min(5,\max(0,g/c)), & c>0.1\,\mathrm{m/s},\\
 5, & \text{otherwise}.
 \end{cases}
\end{equation}
We take the minimum over eligible following interactions in each rollout and average defined values. The cap is 5 seconds.

\paragraph{Interaction efficiency.}
We report average controller turns and total controller input/output tokens per rollout. Token usage is normalized to the base controller; independent reviewer tokens are excluded. Video synthesis efficiency is measured by generation time under the hardware setup described in the main paper.

\subsection{Image and Video Quality}

\paragraph{FID and FVD ($\downarrow$).}
FID~\cite{heusel2017gans} compares generated and recorded frame distributions in Inception feature space, while FVD~\cite{unterthiner2018towards} compares video distributions in I3D feature space. Both use the Fr\'echet distance
\begin{equation}
\begin{aligned}
 d_{\mathrm F}={}&\|\mu_X-\mu_Y\|_2^2+\operatorname{tr}\bigl(C_X+C_Y\\
 &-2(C_X^{1/2}C_YC_X^{1/2})^{1/2}\bigr),
\end{aligned}
\end{equation}
where $(\mu_X,C_X)$ and $(\mu_Y,C_Y)$ are the recorded and generated feature means and covariances.

\paragraph{CLIP-IQA+ and MUSIQ ($\uparrow$).}
These no-reference predictors assess perceptual image quality without requiring a corresponding target frame. CLIP-IQA+ uses learned quality prompts~\cite{wang2023exploring,zhou2026drivinggen}, while MUSIQ uses multiscale image features~\cite{ke2021musiq}. Frame scores are averaged within each video.

\paragraph{DOVER ($\uparrow$).}
DOVER~\cite{wu2023exploring} provides separate technical and aesthetic video-quality scores.

\paragraph{Temporal consistency ($\mathrm{CLIP}^{\mathrm{temp}}$, $\uparrow$).}
Following~\cite{li2026spvc,bai2025recammaster}, we average CLIP similarity between adjacent frames. For normalized frame features $v_t$,
\begin{equation}
 \mathrm{CLIP}^{\mathrm{temp}}
 =\frac{1}{T-1}\sum_{t=2}^{T}v_{t-1}^{\top}v_t.
\end{equation}
Higher similarity indicates greater temporal appearance consistency.

\subsection{Object and Layout Consistency}

\paragraph{Mean adjacent drift (MAD, $\downarrow$).}
MAD~\cite{zhang2026towards} measures changes in object appearance over time. We crop a shared set of target objects using their projected boxes, with identical boxes and timestamps for all methods. Normalized DINOv2 crop features~\cite{oquab2023dinov2} are pooled in consecutive pairs and renormalized. For pooled features $g_1,\ldots,g_K$,
\begin{equation}
 \mathrm{MAD}=\frac{1}{K-1}\sum_{j=2}^{K}(1-g_{j-1}^{\top}g_j).
\end{equation}
Segment scores are averaged within each video. Lower drift indicates more stable appearance.

\paragraph{Agent alignment (NTA-IoU, $\uparrow$).}
NTA-IoU~\cite{zhao2025drivedreamer4d} measures whether generated participants appear at their prescribed locations. Target 3D boxes are projected into the camera view and matched to detections of the same semantic group. We average
\begin{equation}
 \operatorname{IoU}(B,\widehat B)
 =\frac{|B\cap\widehat B|}{|B\cup\widehat B|}
\end{equation}
over eligible target observations, assigning zero to unmatched targets. MAD and NTA-IoU jointly assess appearance stability and spatial alignment.

\paragraph{Lane alignment (NTL-IoU, $\uparrow$).}
NTL-IoU~\cite{zhao2025drivedreamer4d} averages the IoU between lane-marking masks projected from the map and those detected in generated frames. Higher overlap indicates better agreement with the prescribed road layout.

\subsection{Source and Background Preservation}

\paragraph{DINO structure distance ($\downarrow$).}
Following FiVE~\cite{li2025five}, we compare spatial self-similarity matrices of DINO attention-key features~\cite{caron2021emerging}. Let $S(I)$ be the token self-similarity matrix for frame $I$, with $M$ tokens. For source frames $X_t$ and generated frames $Y_t$,
\begin{equation}
 D_{\rm struct}=\frac{1}{TM^2}\sum_{t=1}^{T}
 \|S(Y_t)-S(X_t)\|_F^2.
\end{equation}
A smaller distance indicates greater preservation of the source's spatial structure.

\paragraph{Background alignment score (BAS, $\uparrow$).}
BAS~\cite{wang2026horizonforge} compares generated and recorded backgrounds at matched camera poses. For generated frame $Y_t$, let $X_{k_t}$ be the source frame with the closest camera pose and $e_{\rm bg}$ the normalized CLIP feature after masking foreground objects. Then
\begin{equation}
 \mathrm{BAS}=\frac{1}{|\mathcal V|}\sum_{t\in\mathcal V}
 e_{\rm bg}(Y_t)^\top e_{\rm bg}(X_{k_t}),
\end{equation}
where $\mathcal V$ contains valid background pairs. BAS is evaluated only for addition and deletion tasks, as in the main paper.

\subsection{3D Consistency and Camera Control}

\paragraph{WorldScore-3D ($\uparrow$).}
WorldScore~\cite{duan2025worldscore} evaluates whether generated frames admit a consistent 3D reconstruction. It estimates camera motion and scene depth, measures reprojection disagreement across frames, and maps the error to a score from 0 to 100. Higher values indicate greater consistency. Scores are averaged over videos with a valid reconstruction.

\paragraph{Camera-trajectory errors ($\downarrow$).}
We compare estimated and requested camera trajectories after aligning their first poses and fitting a global translation scale. For aligned positions $\widehat x_t$ and target positions $x_t$, let $e_t=\|\widehat x_t-x_t\|_2$. Over $T$ noninitial frames,
\begin{equation}
 \mathrm{ADE}=\frac{1}{T}\sum_{t=1}^{T}e_t,
 \qquad \mathrm{FDE}=e_T.
\end{equation}
Both errors are measured in meters. Mean rotation error is the average angular difference between estimated and target orientations, measured in degrees. These errors assess adherence to the requested camera motion.

\section{Additional Results}
\label{sec:additional-results}

\subsection{Trajectory Intervention}
\label{sec:additional-trajectory-results}

\begin{figure*}[t]
    \centering
    \begin{minipage}[t]{0.49\textwidth}
        \centering
        \textbf{(a) scene-0537: Right turn after yielding}\par\smallskip
        \includegraphics[width=\linewidth]{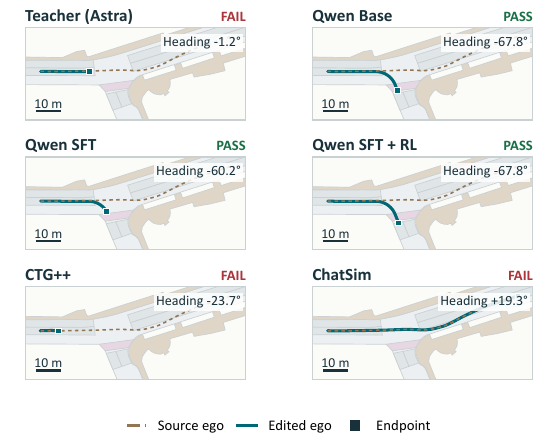}
    \end{minipage}\hfill
    \begin{minipage}[t]{0.49\textwidth}
        \centering
        \textbf{(b) scene-0195: Preserve the approach and take the exit}\par\smallskip
        \includegraphics[width=\linewidth]{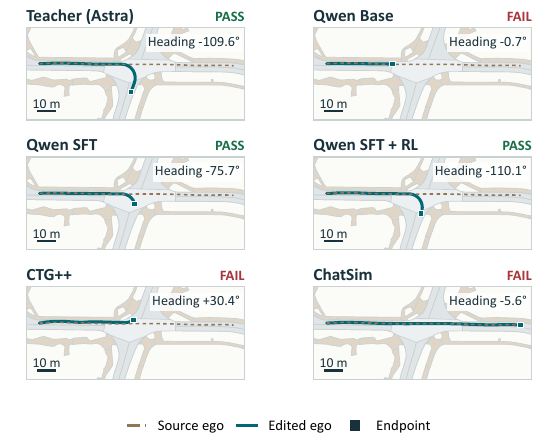}
    \end{minipage}
    \caption{
        \textbf{Executing the requested right turn.}
        Full-clip trajectories for two route-change tasks (19.56\,s and 19.16\,s, respectively).
        The dashed line is the source ego trajectory; the solid line is the edited ego trajectory, and squares mark endpoints.
        Heading changes are measured over the shown interval; negative values indicate clockwise rotation.
        PASS and FAIL are human instruction-alignment ratings.
    }
    \label{fig:trajectory-route-cases}
\end{figure*}

We visualize selected executions from the trajectory intervention experiment, including successful edits and two failures of the SFT+RL controller.
The time windows in route-change instructions identify the target junction or its approach, rather than a deadline for completing the maneuver.
PASS and FAIL in the figures denote human judgments of instruction alignment.

\paragraph{Completing the requested turn.}
Figure~\ref{fig:trajectory-route-cases} shows two right-turn instructions.
In scene-0537, the teacher stops on the approach and remains there for the rest of the clip, leaving the requested turn incomplete.
The base and fine-tuned controllers enter the right branch; SFT+RL yields to pedestrian P03 before resuming the turn.
In scene-0195, the base controller pauses for oncoming traffic but ends before the junction, whereas SFT+RL preserves the earlier approach and enters the requested exit.
The edited ego turns while the source continues straight, and the following vehicle adjusts behind it.
These cases illustrate that a conservative stop alone does not satisfy a route-change instruction: the executed trajectory must also complete the requested maneuver when traffic permits.

\begin{figure}[H]
    \centering
    \includegraphics[width=\linewidth]{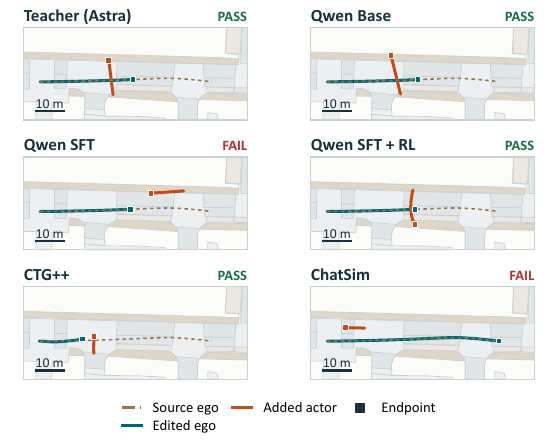}
    \caption{\textbf{Pedestrian crossing and ego yielding (scene-0529).}
    The first 11\,s of a 19.87\,s clip are shown.
    Orange marks the added actor. SFT places the pedestrian along the road edge, while SFT+RL coordinates the crossing with ego yielding and resuming.
    ChatSim inserts a construction vehicle instead of the requested pedestrian.}
    \label{fig:trajectory-pedestrian-case}
\end{figure}

\paragraph{Coordinating a crossing and the ego response.}
Figure~\ref{fig:trajectory-pedestrian-case} compares the addition of a pedestrian crossing ahead of ego.
SFT places the pedestrian along the road edge, without crossing ego's path.
Although ego stops and later resumes, this response does not realize the requested crossing interaction.
SFT+RL instead places the pedestrian on a crossing path and stops ego before their shared crossing point.
The pedestrian clears the ego corridor at approximately 7.5--7.6\,s, and ego resumes at 8.2--8.3\,s.
This ordering demonstrates why the added participant's path and the responses of existing traffic must be evaluated jointly.

\begin{figure*}[t]
    \centering
    \begin{minipage}[t]{0.49\textwidth}
        \centering
        \textbf{(a) scene-0531: Passing the requested left exit}\par\smallskip
        \includegraphics[width=\linewidth]{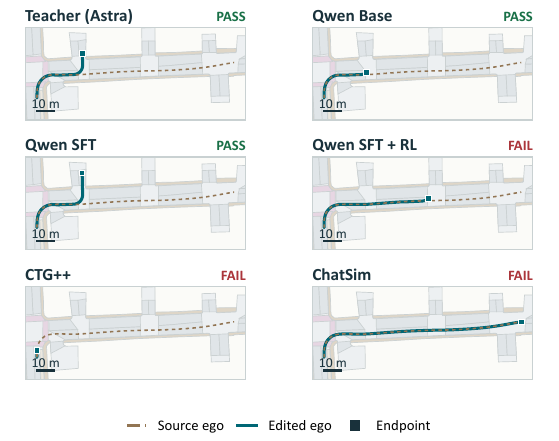}\par\smallskip
        \includegraphics[width=0.9\linewidth]{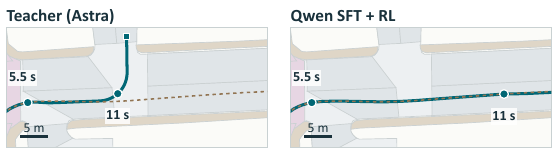}
    \end{minipage}\hfill
    \begin{minipage}[t]{0.49\textwidth}
        \centering
        \textbf{(b) scene-0959: Inserting a car ahead of V05}\par\smallskip
        \includegraphics[width=\linewidth]{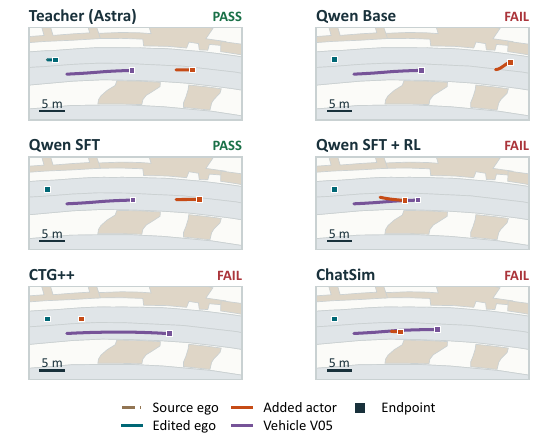}\par\smallskip
        \includegraphics[width=0.9\linewidth]{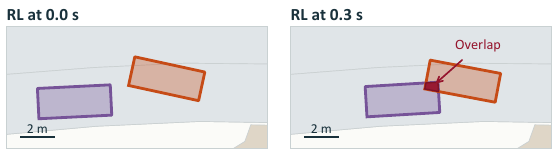}
    \end{minipage}
    \caption{\textbf{Two failures of the SFT+RL controller.}
    Top: six-method comparisons over the full 19.86\,s clip in (a) and the first 2\,s in (b).
    Bottom: close-ups of the decisive events.
    In (a), the teacher takes the requested exit, while SFT+RL continues past it; dots mark ego at 5.5 and 11\,s.
    In (b), the added car (orange) and existing vehicle V05 (purple) overlap at 0.3\,s; dark red marks the footprint intersection.}
    \label{fig:trajectory-failure-cases}
\end{figure*}

\paragraph{Selecting the wrong junction.}
Figure~\ref{fig:trajectory-failure-cases}(a) shows a failure of temporal grounding in scene-0531.
The requested left exit is approached around 5.5\,s, but the SFT+RL controller queries route options from the 10\,s position and selects lanes at a later junction.
Its proposal and subsequent repairs retain that downstream branch.
The final execution yields to oncoming truck V94 without a reported physical failure, yet passes the requested exit before changing heading.
It receives credit for 11 of 14 review criteria but fails the central route-change instruction.
The close-up distinguishes this missed junction from a delayed turn at the correct one.

\paragraph{Placing a vehicle in a closing gap.}
Figure~\ref{fig:trajectory-failure-cases}(b) shows a second failure in scene-0959.
The added car starts ahead of ego and follows the original route, but its placement leaves insufficient space for existing vehicle V05 approaching from behind.
In the final repair, the initial body clearance is only 1.12\,m.
Over the next 0.3\,s, V05 advances 2.70\,m while the added car advances 0.75\,m, closing the gap before the requested speed adjustment takes full effect.
The footprint close-up shows the resulting overlap.
Together, the two failures highlight the need to ground route queries at the requested junction and check insertion gaps throughout the initial speed transition.

\begin{table*}[t]
    \centering
    \caption{\textbf{Additional quality and control evaluation for trajectory-conditioned video synthesis.}
    We report video quality, source-structure preservation, lane alignment, and camera-trajectory errors on the same evaluation set as the main paper.
    Best results are in bold. Metric definitions are given in Sec.~\ref{sec:evaluation-metrics}.}
    \label{tab:additional-video-metrics}
    \small
    \setlength{\tabcolsep}{3pt}
    \renewcommand{\arraystretch}{1.18}
\resizebox{0.8\textwidth}{!}{%
\begin{tabular}{lccccccc}
    \toprule
    \multirow{2}{*}{Method}
    & \multicolumn{2}{c}{DOVER $\uparrow$}
    & Source & Layout & \multicolumn{3}{c}{Camera Control $\downarrow$} \\
    \cmidrule(lr){2-3}\cmidrule(lr){4-4}\cmidrule(lr){5-5}\cmidrule(lr){6-8}
    & Tech. & Aesth.
    & DINO Struct. Dist. $\downarrow$
    & NTL-IoU $\uparrow$
    & Rot. Error ($^\circ$)
    & ADE (m) & FDE (m) \\
    \midrule
    ChatSim~\cite{wei2024editable}
    & 3.81 & 78.17 & 0.06682 & 0.03413 & 7.718 & 12.48 & 17.20 \\
    \midrule
    StreetCrafter~\cite{yan2025streetcrafter}
    & 3.82 & 79.77 & 0.07773 & 0.03739 & 8.749 & 19.06 & 41.75 \\
    SPVC~\cite{li2026spvc}
    & 3.74 & 80.18 & \textbf{0.05472} & 0.03527 & 6.330 & 5.28 & 10.24 \\
    \midrule
    GEN3C~\cite{ren2025gen3c} + DriveEditor~\cite{liang2025driveeditor}
    & 3.76 & 68.81 & 0.06740 & 0.02621 & 7.054 & 7.62 & 14.78 \\
    TrajectoryCrafter~\cite{yu2025trajectorycrafter} +  DriveEditor~\cite{liang2025driveeditor}
    & 3.75 & 75.12 & 0.07605 & 0.02998 & 7.721 & 7.73 & 12.51 \\
    \midrule
    \textbf{Ours}
    & \textbf{4.29} & \textbf{87.32} & 0.06474 & \textbf{0.04087} & \textbf{3.206} & \textbf{4.17} & \textbf{7.89} \\
    \bottomrule
\end{tabular}%
}
\end{table*}

\begin{table*}[t]
    \centering
    \caption{\textbf{Ablation effects on distributional quality, object consistency, and source preservation.}
    Values are differences from the full model (ablated minus full); arrows indicate the preferred direction of the underlying metrics.
    DINO Dist. denotes DINO structure distance. BAS is evaluated only on addition and deletion tasks.}
    \label{tab:ablation-all-metrics}
    \small
    \resizebox{0.8\textwidth}{!}{%
    \begin{tabular}{l*{6}{c}}
        \toprule
        \multirow{2}{*}{Variant}
        & \multicolumn{2}{c}{Distributional Metrics}
        & \multicolumn{2}{c}{Object Consistency}
        & \multicolumn{2}{c}{Source Preservation} \\
        \cmidrule(lr){2-3}\cmidrule(lr){4-5}\cmidrule(lr){6-7}
        & FID $\downarrow$
        & FVD $\downarrow$
        & MAD $\downarrow$
        & NTA-IoU $\uparrow$
        & DINO Dist. $\downarrow$
        & BAS $\uparrow$ \\
        \midrule
        $\Delta$ w/o Both
        & +2.89 & +77.2 & +0.0156 & -0.0159 & +0.01010 & -0.0094 \\
        $\Delta$ w/o Multiview
        & -0.59 & +74.8 & +0.0133 & -0.0166 & +0.01013 & -0.0088 \\
        $\Delta$ w/o Camera Lattice
        & +2.14 & +2.2 & -0.0005 & -0.0099 & -0.00038 & -0.0017 \\
        \bottomrule
    \end{tabular}%
    }
\end{table*}

\subsection{Trajectory-Conditioned Video Synthesis}

Table~\ref{tab:additional-video-metrics} complements the main-paper comparison on the same 124 validation scene--instruction pairs.
Our method achieves the highest DOVER technical and aesthetic scores and the highest NTL-IoU, indicating better perceptual video quality and agreement with the prescribed road layout.
It also yields the lowest camera rotation error, ADE, and FDE, reducing these errors by approximately 49\%, 21\%, and 23\%, respectively, relative to SPVC, the strongest baseline on all three measures.
These results show improved adherence to both the rotational and translational components of the requested camera motion.

SPVC achieves the lowest DINO structure distance (0.05472), followed by our method (0.06474).
This stronger source-structure preservation is consistent with the main-paper observation that SPVC benefits from an additional original-video reference.

\subsection{End-to-End Traffic Scene Editing}
\label{sec:additional-end-to-end-results}

\begin{table}[H]
    \centering
    \caption{
        \textbf{Video quality and source-structure preservation in end-to-end traffic scene editing.}
    }
    \label{tab:additional-end-to-end-metrics}
    \small
    \setlength{\tabcolsep}{3pt}
    \renewcommand{\arraystretch}{1.18}
    \resizebox{\linewidth}{!}{%
    \begin{tabular}{l*{3}{c}}
        \toprule
        \multirow{2}{*}{Method}
        & \multicolumn{2}{c}{Video Quality}
        & \multicolumn{1}{c}{Source Preservation} \\
        \cmidrule(lr){2-3}
        \cmidrule(lr){4-4}
        & DOVER Tech. $\uparrow$
        & DOVER Aesth. $\uparrow$
        & DINO Dist. $\downarrow$ \\
        \midrule
        ChatSim~\cite{wei2024editable}
        & 3.52 & 77.44 & 0.02073 \\
        JoyAI~\cite{xiao2026joyai}
        & 4.09 & 81.67 & 0.02906 \\
        Bernini~\cite{team2026bernini}
        & 3.63 & 75.68 & 0.02571 \\
        \midrule
        \textbf{Ours}
        & 4.64 & 82.55 & 0.08236 \\
        \bottomrule
    \end{tabular}%
    }
\end{table}

We further assess perceptual video quality and source-structure preservation on the 120 scene--instruction pairs used for end-to-end editing.
Our method achieves the highest DOVER technical and aesthetic scores among the compared methods (Table~\ref{tab:additional-end-to-end-metrics}).
Its larger DINO structure distance indicates greater deviation from the source's spatial structure.
Together with the human evaluation in the main paper, these results show that improved video quality and editing success can accompany reduced source-structure preservation.

\subsection{Additional Qualitative Comparisons}
\label{sec:additional-qualitative-results}

\begin{figure*}[htbp]
    \centering
    \includegraphics[width=\textwidth]{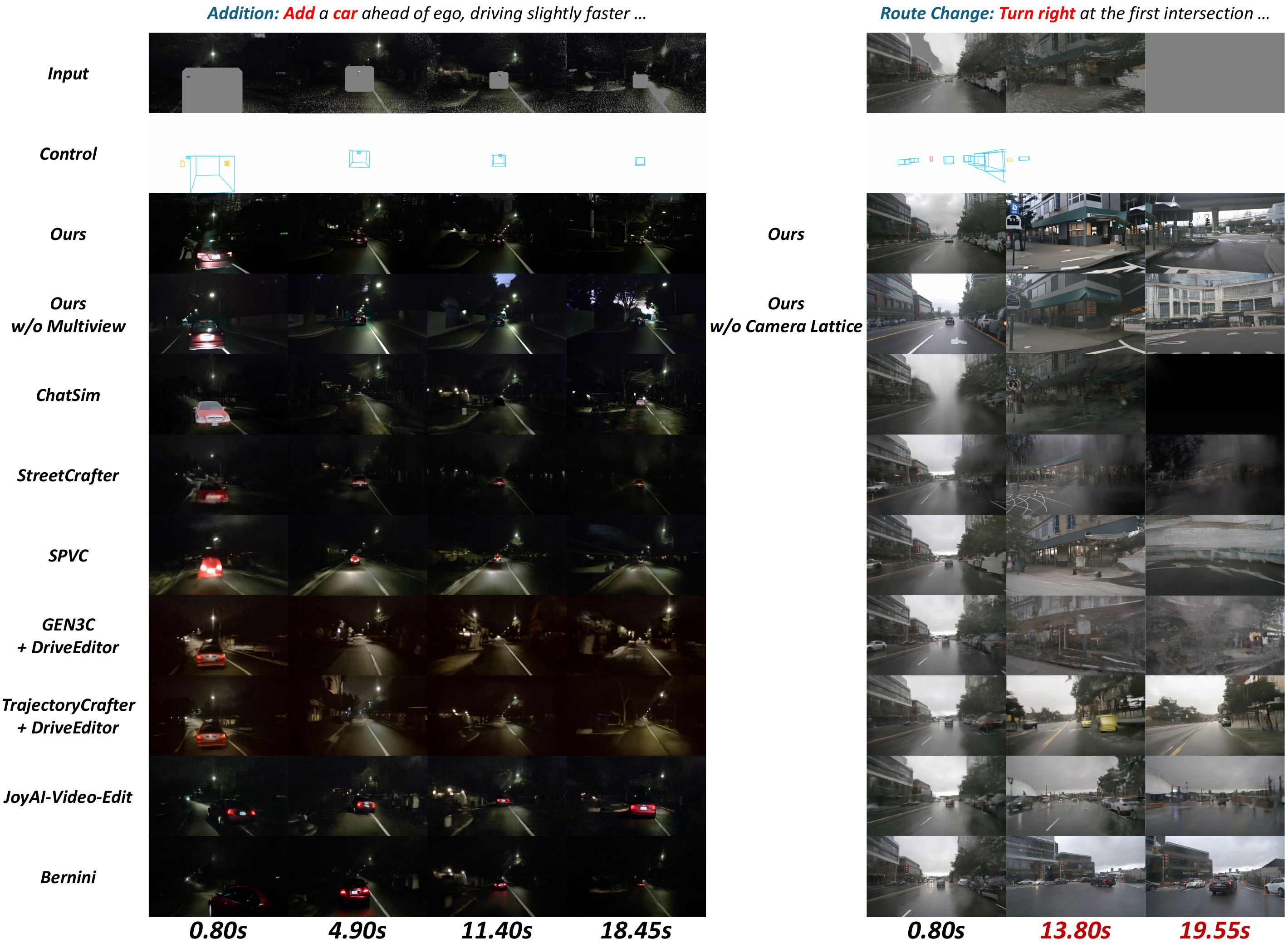}
    \caption{
        \textbf{Nighttime vehicle addition and right-turn editing.}
        Left: add a car ahead of ego, moving slightly faster in a nighttime scene.
        Right: turn right at the first intersection of a different scene.
        The corresponding ablations remove the multiview appearance branch (left) and the rendered camera lattice (right).
        Gray regions in the reference video indicate missing support; colored map surfaces are omitted from the control visualization for clarity.
        Red timestamps on the right mark frames after the turn.}
    \label{fig:qualitative_supp}
    \vspace{-1em}
\end{figure*}

\paragraph{Nighttime vehicle addition.}
The left example in Fig.~\ref{fig:qualitative_supp} adds a car ahead of ego, moving slightly faster along the road.
Our model produces a consistent rear view of the added car across the sampled frames while retaining the dark surroundings and localized street lighting.
Removing the multiview appearance branch introduces larger changes in background illumination, including brighter, bluish regions in later frames.
ChatSim retains visible rendering artifacts, while several generative baselines alter the road appearance or lighting as the sequence progresses.
This example illustrates the importance of maintaining both object appearance and the surrounding low-light context during insertion.

\paragraph{Right turn at another intersection.}
The right example changes ego's route to turn right at the first intersection.
The Gaussian reference provides little support after the viewpoint changes, with the final reference frame entirely gray.
Our full model synthesizes the new view through the turn, retaining a connected roadway and a coherent corner building across the sampled frames.
Without the rendered camera lattice, the later views differ in road direction and facade alignment.
Several baselines instead remain closer to the original approach or exhibit blurred and inconsistent geometry after the turn.
These comparisons illustrate the complementary roles of multiview appearance conditioning and explicit camera-motion guidance when reference observations are incomplete.

\subsection{Quantitative Results for Ablation Study}
\label{sec:quantitative-ablation-results}

We evaluate the two conditioning components through the ablations in \cref{tab:ablation-all-metrics}.
Removing multiview appearance conditioning increases FVD by 74.8, raises MAD and DINO structure distance, and lowers NTA-IoU and BAS, supporting its contribution to object consistency and source preservation.
Removing both components worsens all six metrics.
Single-component ablations yield small improvements in a few metrics, including FID without multiview conditioning and MAD and DINO distance without the camera lattice.

The rendered camera lattice provides motion cues for synthesizing backgrounds in regions without reference support.
The reported metrics do not specifically evaluate background-motion consistency within these regions.
Its contribution is more apparent in the right-turn example in \cref{fig:qualitative_supp}: as the camera moves beyond the supported reference views, the lattice guides the generated background motion to follow the prescribed camera trajectory and maintain spatial coherence across frames.



\newpage

{
    \small
    \setlength{\bibsep}{0pt} 
    \bibliographystyle{ieeenat_fullname}
    \bibliography{main}
}